\documentclass[letterpaper]{article}
\usepackage[preprint]{aaai2027_zh}
\usepackage{natbib}
\usepackage[T1]{fontenc}
\usepackage{tgtermes,tgheros,tgcursor}

\usepackage{graphicx}
\usepackage{tikz}
\usetikzlibrary{arrows.meta}
\usepackage{xcolor}
\definecolor{citationBlue}{RGB}{31,90,148}
\makeatletter
\let\SSevenOriginalCitationText\NAT@hyper@
\renewcommand{\NAT@hyper@}[1]{%
  \textcolor{citationBlue}{\SSevenOriginalCitationText{#1}}}
\makeatother
\usepackage{amsmath,amssymb,booktabs}
\usepackage{tabularx,array}
\usepackage{multirow,cuted}
\makeatletter
\ifdefined\quitvmode\else
  \let\quitvmode\leavevmode@ifvmode
\fi
\makeatother
\usepackage{caption}
\usepackage{placeins}
\usepackage{needspace}
\usepackage{float}

\usepackage{algorithm}
\usepackage{algpseudocode}
\floatname{algorithm}{Algorithm}
\algrenewcommand{\algorithmicrequire}{\textbf{Input:}}
\algrenewcommand{\algorithmicensure}{\textbf{Output:}}
\usepackage{tcolorbox}
\tcbuselibrary{breakable}
\newtcolorbox{SSevenCase}[2][]{breakable,colback=blue!2!white,
  colframe=blue!25!black,colbacktitle=blue!7!white,coltitle=black,
  fonttitle=\bfseries,title={#2},boxrule=0.5pt,arc=0pt,
  left=6pt,right=6pt,top=4pt,bottom=4pt,before skip=6pt,after skip=6pt,#1}
\usepackage{etoolbox}
\usepackage{url}
\renewcommand{\refname}{References}
\renewenvironment{abstract}{\centerline{\bf Abstract}\vspace{0.5ex}\setlength{\leftmargini}{10pt}\begin{quote}\small}{\par\end{quote}\vskip 1ex}
\let\cite\citep
\author{Rui Zou}
\affiliations{Gaoling School of Artificial Intelligence, Renmin University of China}
\date{}

\title{Guide as You Go: Experience-Driven Streaming Guidance for Mathematical Reasoning}
\begin{document}
\maketitle
\begingroup
\renewcommand{\thefootnote}{}
\footnotetext{Code and experimental data will be available on GitHub.}
\endgroup
\newcommand{\EnsembleBaseMean}{42.2}
\newcommand{\EnsembleInitialMean}{57.1}
\newcommand{\EnsembleFinalMean}{69.1}
\newcommand{\EnsembleInitialBaseGain}{14.9}
\newcommand{\EnsembleFinalBaseGain}{26.9}
\newcommand{\EnsembleSthreeMean}{61.8}
\newcommand{\EnsembleSthreeGain}{7.4}
\newcommand{\EnsembleBestBMean}{51.0}
\newcommand{\EnsembleBestBGain}{18.1}
\newcommand{\EnsembleBestEnMean}{52.4}
\newcommand{\EnsembleBestEnGain}{16.8}
\newcommand{\EnsembleAceMean}{43.4}
\newcommand{\EnsembleAceGain}{25.7}
\newcommand{\EnsembleProgCoPyMean}{49.9}
\newcommand{\EnsembleProgCoPyGain}{19.3}
\newcommand{\EnsembleLastInitialMean}{46.3}
\newcommand{\EnsembleLastFinalMean}{59.3}
\newcommand{\EnsembleInitialLastGain}{10.7}
\newcommand{\EnsembleFinalLastGain}{9.9}
\newcommand{\EtwoFinalBaseGain}{17.1}
\newcommand{\ScpiBestMean}{42.2}
\newcommand{\EtwoGuidedScpiGain}{4.1}
\newcommand{\ScTwoInitialMean}{46.2}
\newcommand{\ScTwoFinalMean}{62.2}
\newcommand{\EnsembleDifferentSources}{193}

\begin{abstract}
In multistep mathematical reasoning, each step builds on earlier ones. An early error can carry over to later steps and compound until the reasoning fails. An important question for reliable reasoning is how to use past corrections to recognize steps that are prone to error and decide when to prompt a model to check its work before it proceeds. We introduce E2SG (Experience to Streaming Guidance), a streaming guidance framework that draws on past solutions and corrections to identify common sources of error and ways to check and revise the reasoning. When the solver agent reaches a step that has caused problems in the past, the guidance agent can use the reasoning so far to prompt the solver to check that step before continuing. Once the answer is complete, the system verifies it, corrects it if needed, and uses the full record to update its experience library. The process requires no updates to model parameters. We evaluate four large language models on five mathematical problem sets, using each set both to accumulate experience and to evaluate performance. Mean accuracy is \EnsembleBaseMean\% for independent answers, \EnsembleLastInitialMean\% for initial answers with experience-based guidance, and \EnsembleLastFinalMean\% after verification and correction. These results support the value of E2SG for mathematical problem solving and illustrate how models revise individual reasoning steps in response to guidance.
\end{abstract}

\section{Introduction}
Mathematical problem solving is an important test of a large language model's ability to reason over multiple steps. Although models have improved on mathematical benchmarks in recent years, difficult competition problems remain challenging~\cite{balunovic2025matharena,an2025amobench}. Solving such problems typically involves working through conditions, calculations, and deductions in sequence. A calculation error or an overlooked condition can carry over to subsequent steps and gradually lead the solution astray~\cite{lightman2024verify}. Helping a model check and adjust a step while it is still solving the problem is therefore an important question for improving the accuracy of its answers. Correcting a completed answer is like mending a pen after a sheep has escaped. Intervening while the model is still reasoning, so that it can change course, is more like reining in a horse at the edge of a cliff.

Prior work offers three approaches: revising an answer in light of feedback, reusing experience, and intervening during generation. Self-Refine and ProgCo use feedback or program-based verification to revise completed answers~\cite{madaan2023selfrefine,song2025progco}. The outcome can depend on the quality of the feedback and how accurately the error is located~\cite{huang2024selfcorrect,tyen2024errorlocation}. Methods that reuse experience distill reflections and past errors into knowledge or problem-solving principles that can be applied to the problem at hand~\cite{shinn2023reflexion,zhao2024expel,zhang2024leap,sun2024ricp}. Dynamic Cheatsheet and Agentic Context Engineering (ACE) accumulate experience over successive tasks by maintaining an external memory or updating the strategies available in context~\cite{suzgun2026dynamic,zhang2026ace}. SC2SE turns experience from corrections into reusable skills. We build on its approach to accumulating and maintaining experience~\cite{sc2se_manuscript}. For intervention during generation, UAG backtracks and introduces reasoning cues when uncertainty changes, while TrigReason triggers collaboration between models in response to specific risks~\cite{yin-etal-2024-reasoning,zhao-etal-2026-trigreason}. These studies provide a basis for drawing on experience to guide a model and using its current reasoning to decide when to intervene.

\begin{figure}[t]
 \centering
 \includegraphics[width=\linewidth]{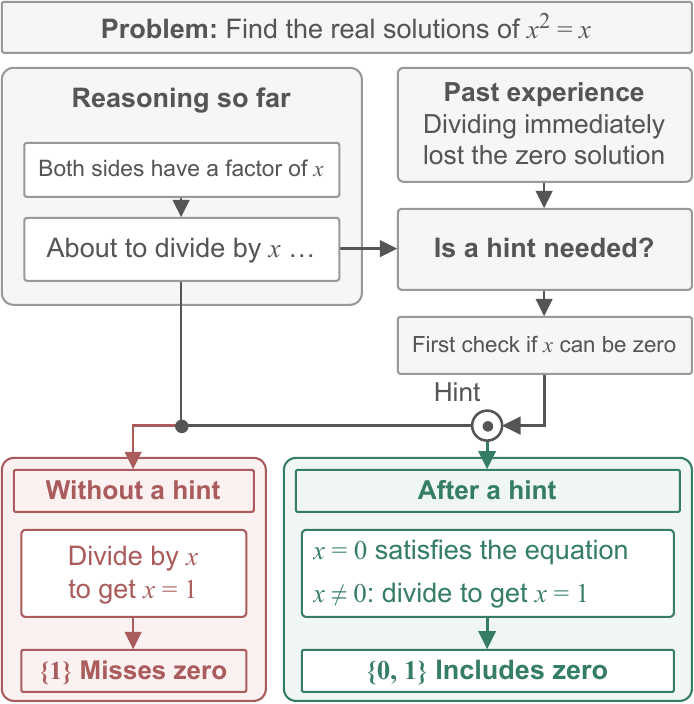}
 \caption{How past experience can prompt guidance during problem solving.}
 \label{fig:s7-intro}
\end{figure}

We ask how past problem-solving experience can help determine what guidance a step calls for and when to intervene before the answer is complete. This requires identifying reusable checks in past solutions and using the reasoning so far to decide whether a check applies, whether the model has already addressed the issue, and whether a hint would still be useful. For example, when solving $x^2=x$ in Figure~\ref{fig:s7-intro}, dividing both sides by $x$ can discard the solution zero. Past solutions suggest a simple check: before dividing by an expression that contains an unknown, check whether the expression could be zero. When the solver reaches this operation, the guidance agent can prompt it to check the condition. If the solver has already done so, the guidance agent can skip the hint and let it continue. Using past experience in an ongoing solution thus involves three related decisions: how to organize that experience, whether help is needed at the current step, and when to send it.

We propose E2SG (Experience to Streaming Guidance), a framework for streaming guidance. E2SG first builds a reusable experience library from past solutions and corrections. It records where mistakes tend to occur and how to check or adjust the reasoning in similar situations. As the solver agent generates its solution, the guidance agent reads the reasoning at intermediate checkpoints. It consults the current library and the record of earlier hints to decide whether help is needed and, if so, selects an existing hint. The system sends the hint while the answer is still being generated and retains the reasoning produced so far. The solver can then check the current step, adjust its subsequent reasoning, and continue. When no intervention is needed, the ongoing solution proceeds. The guidance agent checks again at later checkpoints and can thus provide more than one hint over the course of a solution. After the answer is complete, the system verifies it, corrects it when necessary, and uses the full record to update the library for subsequent guidance. The model parameters remain fixed throughout. Experience accumulated and reused outside the model connects successive rounds of problem solving.

We evaluate four large language models on five mathematical problem sets, using each set both to accumulate experience and to assess performance. Experience-based guidance raises mean initial-answer accuracy by 4.1 percentage points over independent problem solving. After verification and correction, mean accuracy reaches \EnsembleLastFinalMean\%. The component analysis examines the additional gain from verification and correction, and the process statistics record how often experience was used and when guidance was given. For example, in an optimization problem symmetric in $y,z$, the solver working independently set $y=z$ and ended by guessing $2016$. In the guided solution, as soon as it proposed $y=z$, it received a hint asking it to check whether symmetry was sufficient to imply equality. It kept both variables and found the correct minimum of $-9126$ at $y=4$, $z=1/3$. These results support the value of E2SG for mathematical problem solving and illustrate how models revise individual reasoning steps in response to guidance. This approach to offering help when needed may also inform applications that provide step-by-step feedback, such as intelligent tutoring.

Our main contributions are as follows:
\begin{enumerate}
\item We introduce E2SG, a streaming guidance framework in which a solver agent and a guidance agent work together. Before the answer is complete, the framework can insert guidance as needed so that the solver can check its current step, adjust its subsequent reasoning, and continue.
\item We develop a way to accumulate and use problem-solving experience. E2SG draws common problems and ways to check for them from past solutions and corrections, then uses the current reasoning to decide when guidance is needed and what guidance to provide.
\item Across models and problem sets, experience-based guidance improves mean initial-answer accuracy, and post-hoc correction improves accuracy further. Case studies also show that, after receiving guidance, models revised an unproven assumption and checked a calculation before using its result. These cases may inform applications that provide step-by-step feedback, such as intelligent tutoring.
\end{enumerate}

\section{Related Work}
Three lines of work are relevant here: feedback and self-correction, accumulating and reusing experience, and guidance and intervention during generation.

\paragraph{Feedback and self-correction.}
Self-Refine produces actionable feedback on an initial answer and uses it in successive revisions~\cite{madaan2023selfrefine}. On the reasoning tasks examined in earlier work, however, repeated revision without external feedback did not necessarily improve accuracy and sometimes turned correct answers into incorrect ones~\cite{huang2024selfcorrect}. \citet{tyen2024errorlocation} distinguished locating an error from correcting it. Models did better at correction when given the actual error location and allowed to backtrack and rewrite from there. In mathematical reasoning experiments, \citet{lightman2024verify} found that a reward model trained on feedback about intermediate steps selected correct solutions more effectively than one supervised only on final outcomes. ProgCo uses pseudoprograms for verification and revises both the answer and the verification program through reflection~\cite{song2025progco}. These studies provide a basis for checking reasoning steps and using feedback to improve an answer.

\paragraph{Accumulating and reusing experience.}
Reflexion stores reflections as verbal memory for later attempts~\cite{shinn2023reflexion}. ExpeL derives reusable knowledge from interactions~\cite{zhao2024expel}. In mathematical problem solving, LEAP derives principles from errors and supplies them before a new problem is attempted~\cite{zhang2024leap}. RICP combines task-level principles with experience retrieved for the particular problem, so the guidance reflects the task at hand~\cite{sun2024ricp}. Other methods maintain experience over time. Dynamic Cheatsheet continually updates a memory of problem-solving experience~\cite{suzgun2026dynamic}, and Agentic Context Engineering uses generation, reflection, and curation to update its strategy context incrementally as tasks are performed~\cite{zhang2026ace}. SC2SE accumulates experience from corrections as reusable skills~\cite{sc2se_manuscript}.

\paragraph{Guidance and intervention during generation.}
Several methods provide guidance before an answer is complete. Step Guided Reasoning (SGR) alternates between generating guidance for the current step and generating the step itself, without additional fine-tuning~\cite{cao2025stepguided}. Other approaches decide whether to revise a step based on the state of the reasoning. UAG backtracks in response to changes in token uncertainty and introduces reasoning examples before resuming generation~\cite{yin-etal-2024-reasoning}. SMART scores steps with a process reward model or token confidence and uses a larger model to generate a replacement when a score falls below a threshold~\cite{kim2025smart}. TrigReason uses the current reasoning to trigger collaboration, allowing another role to take over certain steps when a specific risk arises~\cite{zhao-etal-2026-trigreason}. In SpecReason, one role proposes candidate steps and another evaluates and, if necessary, corrects them~\cite{pan2025specreason}. ConciseHint addresses overly long reasoning by inserting hints that encourage brevity and adjusting the interval between interventions according to the length of the generated text~\cite{tang-etal-2025-concisehint}.

E2SG builds on SC2SE to accumulate and maintain experience across rounds. It uses past experience together with the current reasoning to choose an existing hint when needed. The same solver agent receives the hint and continues its answer.

\section{Method}
\label{sec:method}
\begin{figure*}[t]
 \centering
 \includegraphics[width=\linewidth]{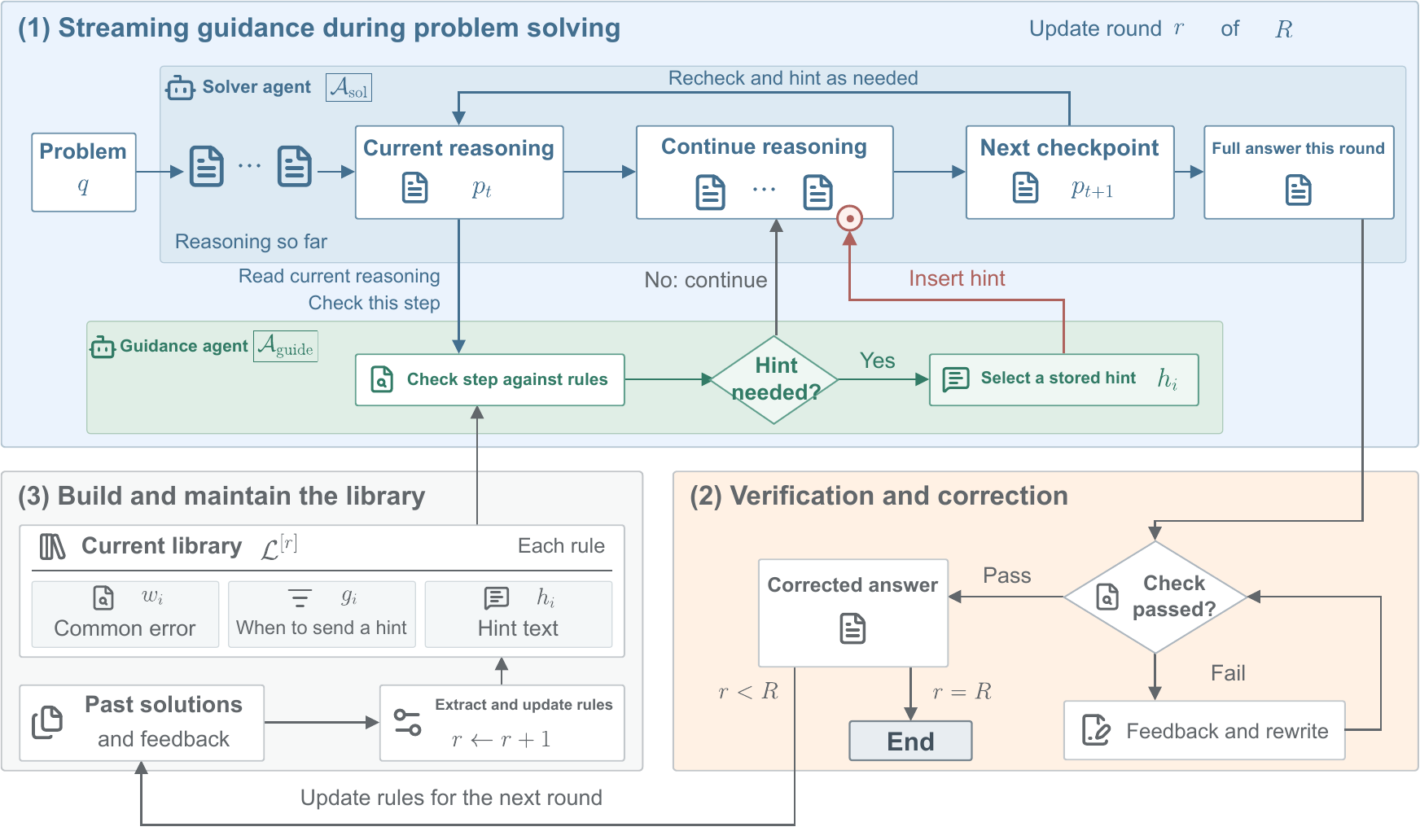}
 \caption{Overview of E2SG.}
 \label{fig:framework}
\end{figure*}

Figure~\ref{fig:framework} shows the three parts of E2SG. (1) Streaming guidance during problem solving. The solver agent generates a solution step by step. The guidance agent checks the current reasoning against the experience library to decide whether a hint is needed and, if so, selects an existing hint to send. The solver then checks the step, adjusts its subsequent reasoning, and continues until it has a complete answer for the round. (2) Verification and correction. The system verifies the completed answer. When correction is needed, it provides feedback for the solver to rewrite the answer and retains the resulting answer. (3) Building and maintaining the experience library. The system uses past solutions and feedback, including hints and records of verification and correction, to identify common sources of error and ways to check for them. It updates the library for the next round of problem solving.

Table~\ref{tab:main_symbols} summarizes the notation.
\begin{table}[!htb]
\centering
\caption{Main notation.}
\label{tab:main_symbols}
{\raggedright Superscript $[r]$ denotes the experience update round, and superscript $(k)$ the revision number. Subscripts $t$ and $i$ index a checkpoint and a rule, respectively. Upright text subscripts identify an answer type or an agent role.\par}
\smallskip
\begin{tabularx}{\linewidth}{@{}l>{\raggedright\arraybackslash}X@{}}
\toprule
Symbol & Meaning \\
\midrule
$q$ & Current problem \\
$\mathcal A_{\mathrm{sol}},\mathcal A_{\mathrm{guide}}$ & Solver agent and guidance agent \\
$r,R$ & Number of completed experience updates and total number of updates \\
$t,i$ & Checkpoint index within a problem and rule index \\
$\mathcal L^{[r]}$ & Experience library after update round $r$ \\
$p_t,p_{t+1},z_t$ & Reasoning at the current and next checkpoints, and new reasoning generated between them \\
$C_t$ & Message context of the current solver interaction \\
$H_t$ & Record of previously sent hints \\
$u_t$ & Hint sent at the current checkpoint \\
$y_{\mathrm{init}}^{[r]},y_{\mathrm{corr}}^{[r]}$ & Complete initial answer for this round and answer retained after verification and correction \\
$y^{(k)},C_{\mathrm{corr}}^{(k)}$ & Current answer after $k$ rewrites and its correction context \\
$\mathcal T^{[r]}$ & Solution, verification, and correction records for the problems solved with $\mathcal L^{[r]}$ \\
\bottomrule
\end{tabularx}
\end{table}

\subsection{Streaming Guidance During Problem Solving}
\label{sec:streaming_guidance}
For a problem $q$, the solver agent $\mathcal A_{\mathrm{sol}}$ generates text from a message context $C$. We denote its output by $\mathcal A_{\mathrm{sol}}(C)$. The context contains the problem, prior interactions, and instructions for the current task. In streaming mode, the solver generates its solution incrementally. Before the answer is complete, the guidance agent $\mathcal A_{\mathrm{guide}}$ checks the current reasoning and selects a hint when needed. Each agent comprises a language model, an interaction context, and a control procedure. Both can use the same underlying model configuration. Verification and correction form one module. Building and maintaining the experience library form another. Appendix~\ref{app:agent_prompts} gives the English prompts for both agents and their input and output formats.

The experience library stores guidance rules drawn from past solutions. We first describe how the agents use an existing library. Section~\ref{sec:experience_maintenance} describes how it is initialized and updated. Let $r$ denote the number of completed experience updates. In this section, we fix the problem and round and omit the common round superscript from quantities within a problem. With $\ell_i$ denoting rule $i$, the library after update round $r$ is
\begin{equation}
 \mathcal L^{[r]}=\{\ell_i\}_{i=1}^{m^{[r]}},\qquad
 \ell_i=(n_i,w_i,g_i,h_i).
  \label{eq:rule_library}
\end{equation}

Here $m^{[r]}$ is the number of rules, $n_i$ is the rule name, and $w_i$ records a point where errors have occurred in the past. The condition $g_i$ describes in natural language when a hint is needed, and $h_i$ is a short, fixed hint. Each rule also stores an identifier and any available information about its source. In the $x^2=x$ example in Figure~\ref{fig:s7-intro}, $g_i$ could read “about to divide both sides by $x$ without having considered $x=0$,” and $h_i$ could read “first check whether $x=0$ is also a solution of the original equation.” The guidance agent reads these rules. The solver's initial context does not contain the full library.

The solver generates its solution incrementally. At checkpoint $t$, let $p_t$ denote the text and derivations generated so far that are visible through the interface, and let $H_t$ record the hints sent so far. At the start of each problem, $H_t$ is empty. The system first looks for a natural boundary in the generated text. If the solver has yet to reach the final answer and the library contains rules, a semantic router decides whether this boundary warrants a call to the guidance agent. At a qualifying checkpoint, the guidance agent reads the problem, current reasoning, hint history, and library. It selects an applicable rule or skips the checkpoint. We denote its response by $a_t$ and expect either a rule identifier or $\mathrm{SKIP}$:
\begin{equation}
 a_t=\mathcal A_{\mathrm{guide}}(q,p_t,H_t,\mathcal L^{[r]}).
  \label{eq:action}
\end{equation}

The guidance agent compares the trigger condition $g_i$ with the current reasoning. It checks whether the rule applies, whether the issue has already been addressed, and whether guidance is still needed at this point. It returns the rule identifier $a_t=i$ if guidance is needed and $\mathrm{SKIP}$ otherwise.

Let $u_t$ denote the hint sent at this checkpoint. Once the guidance agent selects rule $i$, the system retrieves the corresponding hint $h_i$ from the current library $\mathcal L^{[r]}$. It sends the hint only if it differs from the last hint sent:
\begin{equation}
 u_t=\begin{cases}
 h_i, &\text{rule }i\text{ selected, hint not repeated},\\
 \varnothing, &\text{otherwise}.
 \end{cases}
  \label{eq:hint_delivery}
\end{equation}
Here $\varnothing$ means that no hint is sent. The repetition check compares the hint only with the last one sent. The first hint requires no comparison. After sending $u_t$, the system adds it to $H_t$. If no hint is sent, the current generation stream continues. Appendix~\ref{app:protocol} describes the delivery checks.

When $u_t\ne\varnothing$, the system stops generation and retains the reasoning produced so far. It adds the hint as a new message to the context $C_t$, along with an instruction to continue, and calls the same solver agent to resume its answer. Let $\operatorname{Insert}$ denote the operation that adds the hint and the continuation instruction, and let $C_t^+$ be the resulting context:
\begin{equation}
 \begin{aligned}
 C_t^+&=\operatorname{Insert}(C_t,u_t),\\
 z_t&=\mathcal A_{\mathrm{sol}}(C_t^+),\\
 p_{t+1}&=p_t\Vert z_t.
 \end{aligned}
  \label{eq:resume}
\end{equation}

The system reads the solver's output up to the next checkpoint or the end of the answer. The new reasoning produced in this interval is $z_t$, and $p_{t+1}$ is the reasoning at that point. The operator $\Vert$ denotes text concatenation. The solver is asked to check for itself whether the suggestion is sound and then continue solving the original problem. At the next qualifying checkpoint, the guidance agent uses the updated reasoning and hint history to decide again whether guidance is needed, following Equations~\eqref{eq:action} and~\eqref{eq:hint_delivery}. Repeating this process allows multiple hints to be sent within a single solution as needed.

\subsection{Verification and Correction}
\label{sec:complete_verification}
When streaming generation ends, let $y_{\mathrm{init}}^{[r]}$ denote the complete initial answer for the round. The system verifies the current answer. If it fails verification and the rewrite limit has yet to be reached, the system provides feedback and the solver rewrites the answer for another check. Let $y^{(0)}=y_{\mathrm{init}}^{[r]}$, with $k$ denoting the number of completed rewrites. We fix the problem and round and omit the common round superscript from quantities in the correction process.

The function $\operatorname{Verify}$ extracts the answer, verifies it, and generates feedback if verification fails. It returns the verification status $v^{(k)}$ and correction feedback $f^{(k)}$ when needed. The statuses $\mathrm{PASS}$ and $\mathrm{FAIL}$ denote a pass and a failure, respectively. For a rewrite, the system uses the correction template to assemble the problem, current answer, feedback, and full-rewrite instruction into the context $C_{\mathrm{corr}}^{(k)}$. The same solver agent then generates a new answer:
\begin{equation}
 \begin{aligned}
 (v^{(k)},f^{(k)})&=\operatorname{Verify}(q,y^{(k)}),\\
 y^{(k+1)}&=\mathcal A_{\mathrm{sol}}(C_{\mathrm{corr}}^{(k)}),\\[-2pt]
 &\qquad \text{only if }v^{(k)}=\mathrm{FAIL},\quad k<3.
 \end{aligned}
  \label{eq:posthoc}
\end{equation}

Each rewrite produces a new, complete answer for verification. No streaming hints are sent during this stage. If the answer passes verification, the maximum of three rewrites is reached, or verification is unavailable, the system stops and retains the current answer as $y_{\mathrm{corr}}^{[r]}$. When verification is unavailable, the system records the reason separately and does not count the answer as having passed. Appendix~\ref{app:method_revision_details} explains how long contexts are compressed.

For each problem in the round, the system records the visible reasoning, complete initial answer, hints sent, internal verification status, correction feedback, and final retained answer. Together these form the record $\mathcal T^{[r]}$ used to build and maintain the library in Section~\ref{sec:experience_maintenance}.

\subsection{Building and Maintaining the Experience Library}
\label{sec:experience_maintenance}
The system forms guidance rules by identifying common sources of error and corresponding checks in past solutions and feedback. It then updates the library as new solutions become available. Initially, $r=0$ and $\mathcal L^{[0]}=\varnothing$. For each problem, the system reuses the matching shared complete initial answer and runs verification and correction. It collects the resulting records into $\mathcal T^{[0]}$ and uses them to build the first library, $\mathcal L^{[1]}$.

In subsequent rounds, the system uses the current library $\mathcal L^{[r]}$ for problem solving, verification, and correction, yielding the round's records $\mathcal T^{[r]}$. It groups the records by success or failure according to internal feedback and analyzes them in small batches. It proposes edits that add, replace, or remove rules. Let $E^{[r]}$ denote these proposals. The function $\operatorname{Propose}$ generates them, and $\operatorname{Update}$ checks and merges them and updates the library. The budget $B$ limits how many proposals can be adopted in a round:
\begin{equation}
 \begin{aligned}
 E^{[r]}&=\operatorname{Propose}(\mathcal T^{[r]},\mathcal L^{[r]}),\\
 \mathcal L^{[r+1]}&=\operatorname{Update}(\mathcal L^{[r]},E^{[r]};B),
 \quad 0\le r<R.
 \end{aligned}
  \label{eq:rule_update}
\end{equation}

The system checks and merges the proposals, selects those to adopt within budget $B$, and updates the library. The checks guard against rules that tell the solver to grade an answer after completion or simply provide the answer. The budget counts proposals, and one proposal can contain several rules. Appendix~\ref{app:method_revision_details} gives the order of the checks.

Figure~\ref{fig:framework} shows problem solving and library updates for $r=1,\ldots,R$. When $r<R$, the system updates the library using the current round's records to obtain $\mathcal L^{[r+1]}$, sets $r\leftarrow r+1$, and starts the next round. When $r=R$, it evaluates the final library and stops. We use $R=4$, giving four experience updates followed by a final evaluation.

The library is fixed while each problem is being solved and is updated only between rounds. Neither the guidance agent nor the rule maintenance procedure receives reference answers. Appendix~\ref{app:protocol} describes the implementation settings, compression details, and information available to each component. Appendix~\ref{app:algorithm} provides pseudocode.

\section{Experiments}
\label{sec:experiments}

We first compare the methods' answers, then examine how E2SG's accuracy changes across stages and how experience-based guidance and post-hoc correction contribute. We next examine which answers change during verification and correction, how often different groups receive hints, and how different models perform when paired for guidance. We conclude with two cases that connect a hint sent during generation to the reasoning that follows. Appendix~\ref{app:planned} reports experience reuse across datasets.

\begin{table*}[!t]
\centering
\caption{Main results for the four models (accuracy, \%).}
\label{tab:main_results}

\begingroup\fontsize{9.5}{12}\selectfont\setlength{\tabcolsep}{0pt}
\renewcommand{\arraystretch}{1.20}
\newcommand{\EtooAlignedCI}[2]{\ensuremath{[\makebox[2.2em][r]{$#1$},\,\makebox[2.2em][r]{$#2$}]}}
\begin{tabular*}{\linewidth}{@{}>{\centering\arraybackslash}p{.108\linewidth}@{\hspace{3pt}}>{\raggedright\arraybackslash}p{\dimexpr.192\linewidth-3pt\relax}*{4}{>{\centering\arraybackslash}p{.112\linewidth}}>{\centering\arraybackslash}p{.120\linewidth}>{\centering\arraybackslash}p{.132\linewidth}@{}}
\toprule
Group & Method & \shortstack{DeepSeek\\V4.1-Flash} & \shortstack{DeepSeek\\V4-Pro-0813} & \shortstack{Qwen3.6\\35B-A3B-FP8} & \shortstack{GPT-5.6\\Luna} & Mean & \shortstack{95\% CI\\for gain} \\
\midrule
Baseline & Base & 52.9 & 38.8 & 53.5 & 23.5 & \makebox[55pt][l]{\makebox[26pt][r]{42.2}\textsubscript{\,\scriptsize }} & --- \\
\midrule
\multirow{7}{*}{{\footnotesize\shortstack{Experience\\and process\\guidance}}} & Dynamic Cheatsheet & 55.9 & \textit{44.7} & 51.2 & 15.9 & \makebox[55pt][l]{\makebox[26pt][r]{41.9}\textsubscript{\,\scriptsize \textcolor[HTML]{B64242}{-0.3}}} & \EtooAlignedCI{-3.7}{3.1} \\
 & ACE & 54.1 & \textit{44.7} & 52.4 & 22.4 & \makebox[55pt][l]{\makebox[26pt][r]{43.4}\textsubscript{\,\scriptsize \textcolor[HTML]{287A54}{+1.2}}} & \EtooAlignedCI{-1.2}{3.5} \\
 & TrigReason & 54.1 & 37.1 & 53.5 & 24.1 & \makebox[55pt][l]{\makebox[26pt][r]{42.2}\textsubscript{\,\scriptsize \textcolor[HTML]{697985}{+0.0}}} & \EtooAlignedCI{-2.9}{2.9} \\
 & SpecReason & \textit{56.5} & 37.6 & 50.6 & 22.4 & \makebox[55pt][l]{\makebox[26pt][r]{41.8}\textsubscript{\,\scriptsize \textcolor[HTML]{B64242}{-0.4}}} & \EtooAlignedCI{-3.5}{2.6} \\
 & ConciseHint & 55.3 & 34.7 & 43.5 & 16.5 & \makebox[55pt][l]{\makebox[26pt][r]{37.5}\textsubscript{\,\scriptsize \textcolor[HTML]{B64242}{-4.7}}} & \EtooAlignedCI{-8.1}{-1.3} \\
 & SC2SE\textsubscript{init} & \textbf{58.8} & 44.1 & \textbf{55.9} & \textit{25.9} & \makebox[55pt][l]{\makebox[26pt][r]{\textit{46.2}}\textsubscript{\,\scriptsize \textcolor[HTML]{287A54}{+4.0}}} & \EtooAlignedCI{0.7}{7.4} \\
\cmidrule(l){2-8}
 & E2SG\textsubscript{init} (Ours) & \textit{56.5} & \textbf{47.1} & \textit{54.7} & \textbf{27.1} & \makebox[55pt][l]{\makebox[26pt][r]{\textbf{46.3}}\textsubscript{\,\scriptsize \textcolor[HTML]{287A54}{+4.1}}} & \EtooAlignedCI{0.4}{7.9} \\
\midrule
\multirow{9}{*}{{\footnotesize\shortstack{Answer\\revision and\\selection}}} & Reflex & 60.6 & 38.8 & 56.5 & 31.8 & \makebox[55pt][l]{\makebox[26pt][r]{46.9}\textsubscript{\,\scriptsize \textcolor[HTML]{287A54}{+4.7}}} & \EtooAlignedCI{2.9}{6.6} \\
 & Self-Refine & 62.4 & 52.4 & 58.8 & 30.6 & \makebox[55pt][l]{\makebox[26pt][r]{51.0}\textsubscript{\,\scriptsize \textcolor[HTML]{287A54}{+8.8}}} & \EtooAlignedCI{6.3}{11.5} \\
 & Self-Reflection & 57.1 & 41.8 & 57.6 & 32.9 & \makebox[55pt][l]{\makebox[26pt][r]{47.4}\textsubscript{\,\scriptsize \textcolor[HTML]{287A54}{+5.1}}} & \EtooAlignedCI{3.1}{7.4} \\
 & CheckList & 56.5 & 41.2 & 58.2 & 30.0 & \makebox[55pt][l]{\makebox[26pt][r]{46.5}\textsubscript{\,\scriptsize \textcolor[HTML]{287A54}{+4.3}}} & \EtooAlignedCI{2.2}{6.5} \\
 & ProgCo & 58.8 & 41.8 & 57.1 & 24.7 & \makebox[55pt][l]{\makebox[26pt][r]{45.6}\textsubscript{\,\scriptsize \textcolor[HTML]{287A54}{+3.4}}} & \EtooAlignedCI{1.9}{5.0} \\
 & ProgCo-Py & 63.5 & 48.8 & 60.6 & 26.5 & \makebox[55pt][l]{\makebox[26pt][r]{49.9}\textsubscript{\,\scriptsize \textcolor[HTML]{287A54}{+7.6}}} & \EtooAlignedCI{5.4}{10.0} \\
 & Self-Consistency & 60.0 & 41.2 & 60.0 & 25.9 & \makebox[55pt][l]{\makebox[26pt][r]{46.8}\textsubscript{\,\scriptsize \textcolor[HTML]{287A54}{+4.6}}} & \EtooAlignedCI{1.5}{7.8} \\
 & SC2SE\textsubscript{corr} & \textbf{72.9} & \textbf{65.3} & \textit{63.5} & \textbf{47.1} & \makebox[55pt][l]{\makebox[26pt][r]{\textbf{62.2}}\textsubscript{\,\scriptsize \textcolor[HTML]{287A54}{+20.0}}} & \EtooAlignedCI{15.7}{24.4} \\
\cmidrule(l){2-8}
 & E2SG\textsubscript{corr} (Ours) & \textit{68.8} & \textit{58.2} & \textbf{67.1} & \textit{42.9} & \makebox[55pt][l]{\makebox[26pt][r]{\textit{59.3}}\textsubscript{\,\scriptsize \textcolor[HTML]{287A54}{+17.1}}} & \EtooAlignedCI{13.2}{21.0} \\
\bottomrule
\end{tabular*}\endgroup
\par\vspace{3pt}\begin{minipage}{\linewidth}\footnotesize
Base uses the shared independent answers. The subscript init denotes the complete answer using the final experience library before post-hoc correction, and corr denotes the answer retained after verification and correction. Dynamic Cheatsheet and ACE report online outputs. Self-Consistency uses multiple samples. Mean is the total number correct across four models divided by 680, expressed as a percentage. The small number following it gives the difference from Base in percentage points, calculated from the original counts before rounding. Bold and italic denote the highest and second-highest values in each group, respectively, with ties marked alike. All answers use the same extraction and scoring procedure and include confirmed corrections from review.
Each 95\% CI is a pointwise confidence interval for the method's mean accuracy difference from Base, in percentage points. We use paired resampling stratified by problem set. Appendix~\ref{app:main_uncertainty} gives the procedure and test results.
\end{minipage}
\end{table*}

\subsection{Experimental Setup}
\paragraph{Data and models.}
We use 30 problems each from AIME 2024, AIME 2025~\cite{yentinglin2025aime}, BRUMO 2025, and the February 2025 HMMT, and 50 from AMO-Bench, for a total of 170 problems per model~\cite{huggingfaceh42025aime2024,balunovic2025matharena,an2025amobench}. We evaluate DeepSeek-V4.1-Flash, DeepSeek-V4-Pro-0813, Qwen3.6-35B-A3B-FP8, and GPT-5.6-Luna, referred to as Flash, Pro, Qwen 35B, and Luna. All four models answer the same 170 problems, giving 680 model responses.

\paragraph{Experience updates and answer stages.}
In E2SG, the solver and guidance agents use the same model configuration, and the system also uses it to verify and correct answers and to build and maintain the experience library. Each problem set has its own library. We accumulate experience and assess performance on the same set, evaluating the final library after four rounds of updates.

The main table reports two outputs. E2SG\textsubscript{init} is the complete answer after streaming guidance and before verification and correction. We call it the guided initial answer. E2SG\textsubscript{corr} is the answer retained after verification and any necessary revision. The two answers come from the same solution trajectory, so we can pair them by problem. Base uses the corresponding shared independent initial answers. Reference answers are used only to score correctness and are unavailable to E2SG during guidance and library maintenance.

\paragraph{Comparison methods.}
The experience-maintenance baselines are Dynamic Cheatsheet, ACE, and SC2SE. The process-intervention baselines are TrigReason, SpecReason, and ConciseHint~\cite{zhao-etal-2026-trigreason,pan2025specreason,tang-etal-2025-concisehint}. The post-hoc self-correction baselines are Reflex, Self-Refine, Self-Reflection, CheckList, ProgCo, and ProgCo-Py. Self-Consistency provides a multiple-sampling baseline that selects an answer by agreement among samples~\cite{wang2023selfconsistency}. The main table compares the corresponding outputs in two groups: experience and process guidance, and answer revision and selection.

For both TrigReason and SpecReason, the model under evaluation performs both roles. The post-hoc self-correction methods reuse the matching shared initial answers. Dynamic Cheatsheet and ACE report the answers they produce as they process the problems. ACE uses feedback from reference answers to maintain its experience. SC2SE uses the loose configuration and, like E2SG, reports both the initial answer with the final library (init) and the answer after correction (corr). The main table compares the methods under their respective compute budgets and feedback conditions. Appendix~\ref{app:protocol} gives the detailed settings. Appendix~\ref{app:components} reports a separate, standalone post-hoc correction configuration.

\paragraph{Evaluation.}
We use the same answer extraction and scoring procedure for all methods in the main experiment. Let $N$ be the number of responses evaluated, $y_j$ the $j$th response, $y_j^*$ its reference answer, and $c(y_j,y_j^*)\in\{0,1\}$ its correctness score. Then
\begin{equation}
 \operatorname{ACC}=\frac{100}{N}\sum_{j=1}^{N}c(y_j,y_j^*).
 \label{eq:delta}
\end{equation}
For each model, $N=170$. The mean is the total number of correct answers across all four models divided by 680, expressed as a percentage. Initial and post-correction answers are scored separately under this same procedure. Appendix~\ref{app:protocol} describes the scoring procedure.

Table~\ref{tab:main_results} also reports a 95\% confidence interval for each method's mean accuracy difference from Base. We use paired resampling stratified by problem set, keeping all four models' results on a given problem together. Appendix~\ref{app:main_uncertainty} gives the statistical procedure and test results.

\paragraph{Correction and hint statistics.}
We compare accuracy for independent answers, guided initial answers, and answers after correction. All gains are calculated from the original counts of correct answers. To analyze correction, we group responses by whether the guided initial answer was correct and track what happens after verification and correction. To analyze hints, we group them by whether the shared independent initial answer was correct. We compare the number of hints received during guided solving and the proportion of responses receiving at least one hint. Responses receiving no hints are included.

\subsection{Main Results}
\label{sec:main_results}
\paragraph{Accuracy after experience-based streaming guidance.}
E2SG's combination of experience accumulation and streaming guidance improves accuracy before verification and correction. In Table~\ref{tab:main_results}, mean accuracy rises from \EnsembleBaseMean\% for independent answers to \EnsembleLastInitialMean\% for guided initial answers, the highest in the experience and process guidance group. Initial-answer accuracy is similar on average for E2SG and SC2SE. E2SG scores higher on Pro and Luna, and SC2SE scores higher on Flash and Qwen 35B.

E2SG outperforms all three process-intervention baselines on Pro, Qwen 35B, and Luna. Its mean accuracy is \EtwoGuidedScpiGain{} percentage points higher than that of TrigReason, the strongest of the three. All three baselines improve on Base for Flash, but their average gains across the four models are limited. The gains vary by model.

\paragraph{Accuracy after verification and correction.}
Verification and correction further improve E2SG's mean accuracy to \EnsembleLastFinalMean\%, a gain of \EtwoFinalBaseGain{} percentage points over Base. In the answer revision and selection group, E2SG ranks second to SC2SE in mean accuracy and achieves the group's highest accuracy on Qwen 35B. Section~\ref{sec:component_analysis} examines the change when the same guided initial answers undergo verification and correction.

Section~\ref{sec:historical_process} examines which answers become correct or incorrect after correction. Section~\ref{sec:hint_allocation} examines how hints are distributed between groups, Section~\ref{sec:transfer_analysis} compares cross-model guidance, and Section~\ref{sec:case_analysis} shows how reasoning changes after a hint. Appendix~\ref{app:planned} reports experience reuse across datasets. Appendix~\ref{app:fullresults} gives the full results by method and dataset, and Appendix~\ref{app:budget_accuracy} compares accuracy on DeepSeek Flash under different compute budgets.

\subsection{Stages and Components}
\label{sec:component_analysis}
Table~\ref{tab:stage_results}(a) compares independent answers, guided answers, and answers after correction for all four models. Table~\ref{tab:stage_results}(b) compares all combinations of enabling or disabling experience-based guidance and post-hoc correction. Accuracy is expressed as a percentage and gains in percentage points.
\begin{table}[!htbp]
\centering\small
\caption{Performance by stage and component (accuracy, \%).}
\label{tab:stage_results}
\setlength{\tabcolsep}{3pt}
\par\smallskip (a) Results by stage for the four models\par\smallskip
\begin{tabular}{@{}lrrrrr@{}}
\toprule
Model & \shortstack{Indep.\\answer} & \shortstack{Guided\\answer} & Gain & \shortstack{After\\correction} & Gain \\
\midrule
Flash & 52.9 & 56.5 & +3.5 & 68.8 & +12.4 \\
Pro & 38.8 & 47.1 & +8.2 & 58.2 & +11.2 \\
Qwen 35B & 53.5 & 54.7 & +1.2 & 67.1 & +12.4 \\
Luna & 23.5 & 27.1 & +3.5 & 42.9 & +15.9 \\
\midrule
Mean & 42.2 & 46.3 & +4.1 & 59.3 & +12.9 \\
\bottomrule
\end{tabular}
\par\medskip (b) Component comparison\par\smallskip
\begin{tabular*}{\linewidth}{@{\extracolsep{\fill}}llcc@{}}
\toprule
Model & \shortstack[l]{Experience\\guidance} & \shortstack{Without post-hoc\\correction} & \shortstack{With post-hoc\\correction} \\
\midrule
Flash & Off & 54.7 & 65.9 \\
 & On & 57.1 & 66.5 \\
\midrule
Luna & Off & 20.6 & 41.8 \\
 & On & 28.2 & 42.9 \\
\bottomrule
\end{tabular*}
\par\smallskip
\begin{minipage}{\linewidth}\footnotesize
(a) Gains are in percentage points. (b) Each configuration is evaluated on 170 problems. The library is frozen during target solving. We use the original scores. Appendix~\ref{app:planned} gives settings and sources.
\end{minipage}
\end{table}

All four models achieve higher accuracy with guided answers than with independent answers. Mean accuracy rises from 42.2\% to 46.3\%, a gain of 4.1 percentage points. Pro gains the most, at 8.2 points. This comparison evaluates experience accumulation and streaming guidance together.

Verification and correction further improve accuracy for all four models. Mean accuracy reaches 59.3\%, a gain of 12.9 percentage points over guided answers. This stage uses the saved answers from the same solutions and keeps the experience library fixed. The additional steps are verification and, where needed, rewriting after the answer is complete. The next section breaks this gain down into incorrect answers that became correct and correct answers that became incorrect. Appendix~\ref{app:components} gives a supplementary comparison with standalone post-hoc correction.

\paragraph{Component comparison with a frozen library.}
Table~\ref{tab:stage_results}(b) compares configurations for Flash and Luna on the same 170 problems. For each target dataset, the library is built from the corresponding model's records on the other four datasets and remains frozen while the target problems are solved. We generate separate answers with guidance disabled and enabled and take the outputs before and after correction from each trajectory. This gives all four combinations of the two components. Both model comparisons use the original answer-equivalence scoring procedure. Appendix~\ref{app:planned} gives the settings and scoring sources.

Without post-hoc correction, Flash achieves 57.1\% with the library and 54.7\% without it. For Luna, the corresponding accuracies are 28.2\% and 20.6\%. The gains are 2.4 and 7.6 percentage points, respectively. With post-hoc correction, the gains from guidance are 0.6 and 1.2 points, respectively. Post-hoc correction improves accuracy both with and without guidance. The gain from guidance is smaller after correction but remains positive.

\subsection{Answers Fixed and Errors Introduced During Correction}
\label{sec:historical_process}
\begin{figure}[!htbp]
 \centering
 \includegraphics[width=\linewidth]{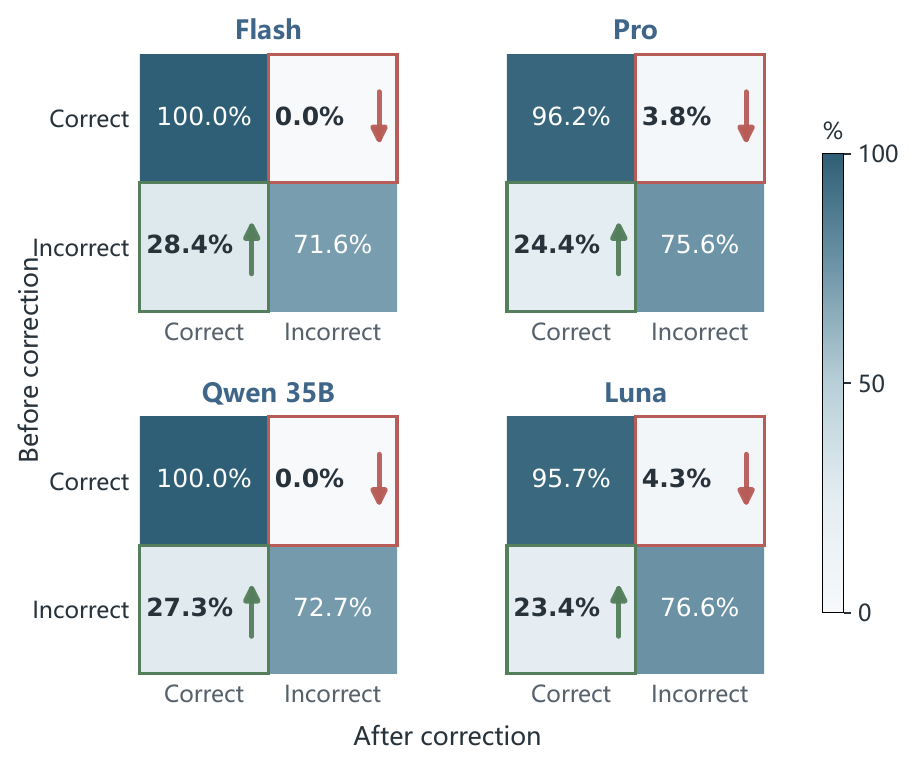}
 \caption{Changes in answer correctness after verification and correction.}
 \label{fig:correction_transition}
\end{figure}

Figure~\ref{fig:correction_transition} groups guided initial answers by correctness and records their outcomes after verification and correction. Each row sums to 100\%. The green upward arrow marks the proportion of incorrect answers that are fixed. The red downward arrow marks the proportion of correct answers that become incorrect. The arrows indicate the desirable direction for each measure.

All four models correct some of their initially incorrect answers, with correction rates of 23.4\%--28.4\%. They retain 95.7\%--100\% of their initially correct answers. Across models, 93 of 365 incorrect initial answers become correct (25.5\%), and 5 of 315 correct initial answers become incorrect (1.6\%). Verification and correction therefore increase the number of correct answers while introducing a small number of errors. Appendix~\ref{app:paired_correction} gives the paired counts for each model.

\subsection{Hint Use}
\label{sec:hint_allocation}
\begin{figure}[!t]
 \centering
 \includegraphics[width=\linewidth]{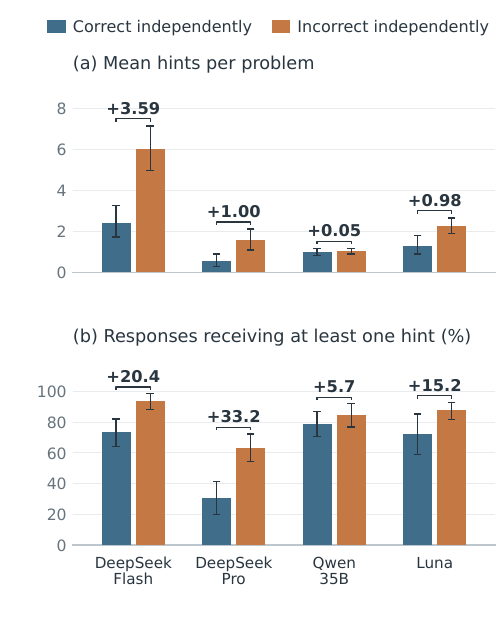}
 \caption{Hint use by correctness of the shared independent answer.}
 \label{fig:hint_allocation}
\end{figure}

Figure~\ref{fig:hint_allocation} groups responses by whether the shared independent initial answer was correct. For each group, it shows the mean number of hints received during guided solving and the proportion of responses receiving at least one hint. Both measures include responses receiving no hints. Error bars are 95\% confidence intervals from resampling stratified by problem set. The value above each bracket gives the difference between the incorrect and correct groups, in hints in the upper panel and percentage points in the lower panel. Appendix~\ref{app:hint_allocation} gives the procedure and group sizes.

For all four models, responses in the independently incorrect group receive more hints on average. The difference is more pronounced for Flash, Pro, and Luna. The two Qwen 35B groups are close. The proportion receiving at least one hint is also higher in the independently incorrect group for every model. For Pro, for example, it is 30.3\% in the correct group and 63.5\% in the incorrect group. Thus, more hints go to the group that performs less well independently. Independent and guided answers come from different attempts: a correct independent answer does not imply that every step in the guided attempt can go unchecked. Section~\ref{sec:case_analysis} shows how particular solutions change after a hint.

Appendix~\ref{app:process_distributions} reports experience use, the full distribution of hint counts, and the position of the first hint. Longer trajectories generally involve more interventions, but the number of interventions alone does not explain accuracy gains. Appendix~\ref{app:hint_association} gives the relevant statistics.

\subsection{Accuracy Across Model Pairings}
\label{sec:transfer_analysis}
\begin{figure}[H]
 \centering
 \includegraphics[width=\linewidth]{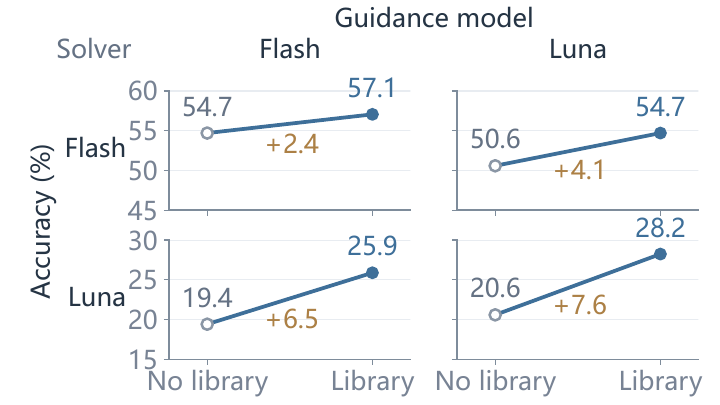}
 \caption{Initial-answer accuracy for four model pairings. The library is frozen after four rounds of updates. Values beside the lines give the gain in percentage points.}
 \label{fig:cross_model_guidance}
\end{figure}

We pair Flash and Luna as solver and guidance agents to examine the gains from the experience library when different models work together. In Figure~\ref{fig:cross_model_guidance}, rows identify the solver and columns identify the guidance model. Each pairing is evaluated on 170 problems, comparing initial-answer accuracy with and without the library. For each target dataset, the library is drawn from the solver model's records on the other four datasets and remains fixed during target solving. When the guidance model changes, the solver model still handles solving, routing, internal verification, and correction. With no library, the guidance agent is never called. Each pairing is compared with its corresponding no-library result.

For all four pairings, initial-answer accuracy with the library exceeds that of the corresponding no-library configuration by 2.4--7.6 percentage points. With Flash guiding Luna, accuracy rises from 19.4\% to 25.9\%. With Luna guiding Flash, it rises from 50.6\% to 54.7\%. The gains are 6.5 and 4.1 percentage points, respectively. These results show that experience can improve answers when different models work together as well as when one model fills both roles. The Luna-guides-Flash configuration was generated in a different batch and scored with a different procedure from the other three. Because the batches differ, we compare each solver--guide pair with its own no-library baseline. Appendix~\ref{app:planned} gives post-correction and cross-dataset results.

\subsection{Streaming Guidance in Two Solutions}
\label{sec:case_analysis}
Table~\ref{tab:streaming_cases} compares an independent and a guided solution produced by the same model for each of two problems. Both independent solutions give incorrect answers. In the guided solutions, one hint arrives just as the model is about to set two variables equal. The other arrives after the model has set up a counting equation and is about to simplify it.

\begin{strip}
\begin{minipage}{\textwidth}
\centering\small
\captionof{table}{Independent and guided solutions to two mathematical problems. The mid-solution hints are abridged.}
\label{tab:streaming_cases}
\begin{tabularx}{\linewidth}{@{}>{\raggedright\arraybackslash}p{0.115\linewidth}*{2}{>{\raggedright\arraybackslash}X}@{}}
\toprule
 & Optimization (AMO-Bench) & Counting residents (AIME 2024) \\
\midrule
Problem & Positive $x,y,z$ satisfy a constraint. Minimize an expression involving $x^2$, $yz$, and $(y+z)^{-2}$. Both the constraint and the objective are symmetric in $y,z$. & All 900 residents own candy. Of the residents, 195 own a diamond ring, 367 a set of golf clubs, and 562 a garden spade. Exactly 437 own two types of items and 234 own three. How many own all four? \\
\addlinespace[4pt]
Independent answer & Set $y=z$ directly and eventually guessed a minimum of $2016$. & Set up the correct equation but computed the remainder as $600$ and concluded that the count had no integer solution. \\
\addlinespace[3pt]
\midrule[0.4pt]
\addlinespace[3pt]
When the hint arrived & The model had just asked whether the minimum occurs at $y=z$ and had yet to make the substitution. & The model had substituted the counts into its equation and had yet to subtract the known terms. \\
\addlinespace[4pt]
Mid-solution hint & Prove that the two variables can be set equal, or continue the derivation with them distinct. & Recalculate term by term and substitute the resulting count back into the original conditions. \\
\addlinespace[4pt]
Guided initial answer & Used $y+z$ and $yz$ and found the minimum $-9126$ at $y=4$, $z=1/3$. & Obtained a remainder of $2024-874-702=448$, found $73$ residents, and verified the count by substitution. \\
\bottomrule
\end{tabularx}
\end{minipage}

\end{strip}

In the optimization problem, the guided solver keeps both variables and finds a minimum at which they have different values. In the counting problem, it computes the counts term by term and substitutes the result back into the original equation. Both initial answers are correct when the solver finishes, and neither triggers post-hoc correction. Appendix~\ref{app:cases} gives the English hints as sent and the derivations.

\section{Conclusion}
We introduced E2SG, a streaming guidance framework that draws on past problem-solving experience. It turns recurring difficulties into trigger conditions and fixed hints. The guidance agent uses the reasoning so far to decide whether to intervene, and the same solver agent continues the solution. Updating the experience library between rounds connects experience from past solutions with guidance on the current problem, without updating model parameters. In experiments with four models on five problem sets, we accumulated experience and evaluated performance on the same sets. We reported the guided initial answers and the answers after correction separately and used paired outcomes for each problem to measure the gain from verification and correction. The call records and solution trajectories show when hints were sent or skipped and how a model changed its reasoning before substituting an assumed value. E2SG illustrates how experience can guide the model when a particular step calls for help, and the results provide empirical support for this approach. It also provides a basis for interactive applications that offer step-by-step feedback.

\section*{Ethics and Scope of Application}
The data consist of mathematical reasoning problems and model outputs. This study did not recruit human participants. Use in an educational setting would require informed consent, privacy protections, an assessment of the risks of incorrect hints, and independent empirical evaluation in teaching. The E2SG guidance agent cannot be considered a reliable substitute for a teacher.

\bibliography{references}

\begin{thebibliography}{25}
\providecommand{\natexlab}[1]{#1}

\bibitem[{Balunovic et~al.(2025)Balunovic, Dekoninck, Petrov, Jovanovi{\'c},
  and Vechev}]{balunovic2025matharena}
Balunovic, M.; Dekoninck, J.; Petrov, I.; Jovanovi{\'c}, N.; and Vechev, M.
  2025.
\newblock {MathArena}: Evaluating {LLM}s on Uncontaminated Math Competitions.
\newblock In \emph{Advances in Neural Information Processing Systems},
  volume~38.

\bibitem[{Berlot-Attwell et~al.(2026)Berlot-Attwell, Sesterhenn, Rudzicz, and
  Si}]{berlot-attwell-etal-2026-llm}
Berlot-Attwell, I.; Sesterhenn, T.; Rudzicz, F.; and Si, X. 2026.
\newblock Is This {LLM} Library Learning? Evaluation Must Account For Compute
  and Behaviour.
\newblock In \emph{Proceedings of the 19th Conference of the European Chapter
  of the Association for Computational Linguistics (Volume 1: Long Papers)},
  3534--3568. Association for Computational Linguistics.

\bibitem[{Cao et~al.(2025)Cao, Zou, Peng, Chen, Ning, and
  Li}]{cao2025stepguided}
Cao, L.; Zou, Y.; Peng, C.; Chen, R.; Ning, W.; and Li, Y. 2025.
\newblock Step Guided Reasoning: Improving Mathematical Reasoning using
  Guidance Generation and Step Reasoning.
\newblock In \emph{Proceedings of the 2025 Conference on Empirical Methods in
  Natural Language Processing}, 21101--21118. Association for Computational
  Linguistics.

\bibitem[{Huang et~al.(2024)Huang, Chen, Mishra, Zheng, Yu, Song, and
  Zhou}]{huang2024selfcorrect}
Huang, J.; Chen, X.; Mishra, S.; Zheng, H.~S.; Yu, A.~W.; Song, X.; and Zhou,
  D. 2024.
\newblock Large Language Models Cannot Self-Correct Reasoning Yet.
\newblock In \emph{International Conference on Learning Representations}.

\bibitem[{{Hugging Face H4}(2025)}]{huggingfaceh42025aime2024}
{Hugging Face H4}. 2025.
\newblock {AIME 2024}.
\newblock Hugging Face dataset.
\newblock Accessed: 2026-09-22.

\bibitem[{Kim et~al.(2025)Kim, Yi, Kim, Yun, and Kim}]{kim2025smart}
Kim, Y.; Yi, E.; Kim, M.; Yun, S.-Y.; and Kim, T. 2025.
\newblock Guiding Reasoning in Small Language Models with {LLM} Assistance.
\newblock \emph{arXiv preprint arXiv:2504.09923}.

\bibitem[{Lightman et~al.(2024)Lightman, Kosaraju, Burda, Edwards, Baker, Lee,
  Leike, Schulman, Sutskever, and Cobbe}]{lightman2024verify}
Lightman, H.; Kosaraju, V.; Burda, Y.; Edwards, H.; Baker, B.; Lee, T.; Leike,
  J.; Schulman, J.; Sutskever, I.; and Cobbe, K. 2024.
\newblock Let's Verify Step by Step.
\newblock In \emph{International Conference on Learning Representations}.

\bibitem[{Liu et~al.(2026)Liu, An, Zhou, Ma, Lin, Lv, Wang, Li, Wang, Cao, and
  Cai}]{an2025amobench}
Liu, J.; An, S.; Zhou, S.; Ma, D.; Lin, Y.; Lv, X.; Wang, X.; Li, X.; Wang, Z.;
  Cao, X.; and Cai, X. 2026.
\newblock {AMO}-Bench: Large Language Models Still Struggle in High School Math
  Competitions.
\newblock In \emph{Findings of the Association for Computational Linguistics:
  ACL 2026}, 2120--2137. Association for Computational Linguistics.

\bibitem[{Madaan et~al.(2023)Madaan, Tandon, Gupta, Hallinan, Gao, Wiegreffe,
  Alon, Dziri, Prabhumoye, Yang, Gupta, Majumder, Hermann, Welleck,
  Yazdanbakhsh, and Clark}]{madaan2023selfrefine}
Madaan, A.; Tandon, N.; Gupta, P.; Hallinan, S.; Gao, L.; Wiegreffe, S.; Alon,
  U.; Dziri, N.; Prabhumoye, S.; Yang, Y.; Gupta, S.; Majumder, B.~P.; Hermann,
  K.; Welleck, S.; Yazdanbakhsh, A.; and Clark, P. 2023.
\newblock {Self-Refine}: Iterative Refinement with Self-Feedback.
\newblock In \emph{Advances in Neural Information Processing Systems},
  volume~36.

\bibitem[{Pan et~al.(2025)Pan, Dai, Zhang, Oliaro, Jia, and
  Netravali}]{pan2025specreason}
Pan, R.; Dai, Y.; Zhang, Z.; Oliaro, G.; Jia, Z.; and Netravali, R. 2025.
\newblock {SpecReason}: Fast and Accurate Inference-Time Compute via
  Speculative Reasoning.
\newblock In \emph{Advances in Neural Information Processing Systems},
  volume~38.

\bibitem[{Shinn et~al.(2023)Shinn, Cassano, Gopinath, Narasimhan, and
  Yao}]{shinn2023reflexion}
Shinn, N.; Cassano, F.; Gopinath, A.; Narasimhan, K.; and Yao, S. 2023.
\newblock {Reflexion}: Language Agents with Verbal Reinforcement Learning.
\newblock In \emph{Advances in Neural Information Processing Systems},
  volume~36.

\bibitem[{Snell et~al.(2025)Snell, Lee, Xu, and Kumar}]{snell2025testtime}
Snell, C.; Lee, J.; Xu, K.; and Kumar, A. 2025.
\newblock Scaling {LLM} Test-Time Compute Optimally Can be More Effective than
  Scaling Parameters for Reasoning.
\newblock In \emph{International Conference on Learning Representations}.

\bibitem[{Song et~al.(2025)Song, Wu, Wang, Liu, Su, and Zheng}]{song2025progco}
Song, X.; Wu, Y.; Wang, W.; Liu, J.; Su, W.; and Zheng, B. 2025.
\newblock {ProgCo}: Program Helps Self-Correction of Large Language Models.
\newblock In \emph{Proceedings of the 63rd Annual Meeting of the Association
  for Computational Linguistics (Volume 2: Short Papers)}, 944--959.
  Association for Computational Linguistics.

\bibitem[{Sun et~al.(2024)Sun, Jiang, Wang, Hou, Zhang, Xie, and
  Huang}]{sun2024ricp}
Sun, H.; Jiang, Y.; Wang, B.; Hou, Y.; Zhang, Y.; Xie, P.; and Huang, F. 2024.
\newblock Retrieved In-Context Principles from Previous Mistakes.
\newblock In \emph{Proceedings of the 2024 Conference on Empirical Methods in
  Natural Language Processing}, 8155--8169. Association for Computational
  Linguistics.

\bibitem[{Suzgun et~al.(2026)Suzgun, Yuksekgonul, Bianchi, Jurafsky, and
  Zou}]{suzgun2026dynamic}
Suzgun, M.; Yuksekgonul, M.; Bianchi, F.; Jurafsky, D.; and Zou, J. 2026.
\newblock Dynamic Cheatsheet: Test-Time Learning with Adaptive Memory.
\newblock In \emph{Proceedings of the 19th Conference of the European Chapter
  of the Association for Computational Linguistics (Volume 1: Long Papers)},
  7080--7106. Association for Computational Linguistics.

\bibitem[{Tang et~al.(2025)Tang, Ma, Fang, and
  Wang}]{tang-etal-2025-concisehint}
Tang, S.; Ma, X.; Fang, G.; and Wang, X. 2025.
\newblock {ConciseHint}: Boosting Efficient Reasoning via Continuous Concise
  Hints during Generation.
\newblock arXiv:2506.18810.

\bibitem[{Tyen et~al.(2024)Tyen, Mansoor, Carbune, Chen, and
  Mak}]{tyen2024errorlocation}
Tyen, G.; Mansoor, H.; Carbune, V.; Chen, P.; and Mak, T. 2024.
\newblock {LLM}s cannot find reasoning errors, but can correct them given the
  error location.
\newblock In \emph{Findings of the Association for Computational Linguistics:
  ACL 2024}, 13894--13908. Association for Computational Linguistics.

\bibitem[{Wang et~al.(2023)Wang, Wei, Schuurmans, Le, Chi, Narang, Chowdhery,
  and Zhou}]{wang2023selfconsistency}
Wang, X.; Wei, J.; Schuurmans, D.; Le, Q.~V.; Chi, E.~H.; Narang, S.;
  Chowdhery, A.; and Zhou, D. 2023.
\newblock Self-Consistency Improves Chain of Thought Reasoning in Language
  Models.
\newblock In \emph{International Conference on Learning Representations}.

\bibitem[{{yentinglin}(2025)}]{yentinglin2025aime}
{yentinglin}. 2025.
\newblock {yentinglin/aime\_2025}.
\newblock \url{https://huggingface.co/datasets/yentinglin/aime_2025}.
\newblock Dataset revision 6f71d77b0b89b9dabe07ab466c51df33f514df7f.

\bibitem[{Yin et~al.(2024)Yin, Sun, Guo, Zeng, Li, Dai, Cheng, Huang, and
  Qiu}]{yin-etal-2024-reasoning}
Yin, Z.; Sun, Q.; Guo, Q.; Zeng, Z.; Li, X.; Dai, J.; Cheng, Q.; Huang, X.; and
  Qiu, X. 2024.
\newblock Reasoning in Flux: Enhancing Large Language Models Reasoning through
  Uncertainty-aware Adaptive Guidance.
\newblock In \emph{Proceedings of the 62nd Annual Meeting of the Association
  for Computational Linguistics (Volume 1: Long Papers)}, 2401--2416.
  Association for Computational Linguistics.

\bibitem[{Zhang et~al.(2026)Zhang, Hu, Upasani, Ma, Hong, Kamanuru, Rainton,
  Wu, Ji, Li, Thakker, Zou, and Olukotun}]{zhang2026ace}
Zhang, Q.; Hu, C.; Upasani, S.; Ma, B.; Hong, F.; Kamanuru, V.; Rainton, J.;
  Wu, C.; Ji, M.; Li, H.; Thakker, U.; Zou, J.~Y.; and Olukotun, K. 2026.
\newblock Agentic Context Engineering: Evolving Contexts for Self-Improving
  Language Models.
\newblock In \emph{International Conference on Learning Representations}.

\bibitem[{Zhang et~al.(2024)Zhang, Madaan, Gao, Zheng, Mishra, Yang, Tandon,
  and Alon}]{zhang2024leap}
Zhang, T.; Madaan, A.; Gao, L.; Zheng, S.; Mishra, S.; Yang, Y.; Tandon, N.;
  and Alon, U. 2024.
\newblock In-Context Principle Learning from Mistakes.
\newblock In \emph{Proceedings of the 41st International Conference on Machine
  Learning}, volume 235 of \emph{Proceedings of Machine Learning Research},
  59520--59558. PMLR.

\bibitem[{Zhao et~al.(2024)Zhao, Huang, Xu, Lin, Liu, and
  Huang}]{zhao2024expel}
Zhao, A.; Huang, D.; Xu, Q.; Lin, M.; Liu, Y.-J.; and Huang, G. 2024.
\newblock {ExpeL}: {LLM} Agents Are Experiential Learners.
\newblock In \emph{Proceedings of the AAAI Conference on Artificial
  Intelligence}, volume~38, 19632--19642.

\bibitem[{Zhao et~al.(2026)Zhao, Peng, Nguyen, Li, Wang, Fu, and
  Zhao}]{zhao-etal-2026-trigreason}
Zhao, Y.; Peng, Y.; Nguyen, C.-T.; Li, Z.; Wang, X.; Fu, X.; and Zhao, H. 2026.
\newblock {TrigReason}: Trigger-Based Collaboration between Small and Large
  Reasoning Models.
\newblock In \emph{Findings of the Association for Computational Linguistics:
  ACL 2026}, 6700--6718. Association for Computational Linguistics.

\bibitem[{Zou et~al.(2026)Zou, Zhu, Wei, and Wen}]{sc2se_manuscript}
Zou, R.; Zhu, Y.; Wei, M.; and Wen, J.-R. 2026.
\newblock From Self-Correction to Self-Evolution: Agentic Test-Time Learning
  for Mathematical Reasoning.
\newblock Zenodo preprint.

\end{thebibliography}
\clearpage
\appendix
\section{Experimental Protocol and Reproducibility}
\label{app:protocol}

\subsection{Data, Models, and Runs}
In the main E2SG experiment, Flash, Pro, Qwen 35B, and Luna each answer the same 170 problems, giving 680 responses. Each problem set has a separate experience library. After four rounds of updates, we use the final library to generate answers and report both the guided initial answer (init) and the answer after correction (corr), as in the main table. All four models use the loose configuration, and we report the final stage directly. The main results, the per-dataset results, and Table~\ref{tab:stage_results}(a) use the same scoring procedure and draw on response sources fixed in advance. Table~\ref{tab:stage_results}(b) uses the scores from the corresponding historical runs.

For results scored with the shared procedure, we count per-problem records from the evaluation snapshot by model, method, answer stage, and dataset, and check them against the four-model summary. The evaluation measures answer correctness. It leaves the original responses, the verification flags saved during generation, and the existing candidate selections intact. We report one decimal place in the main table, the final-library evaluation, and the component and per-dataset accuracy tables. Each model's accuracy is the number correct out of 170. The mean uses the total number correct out of 680 across all models, weighting datasets by problem count. The exported records retain input-file hashes, method mappings, and integer counts so the reported values and differences in percentage points can be checked.

The shared initial answers and the answers selected by each method go through the same extraction and scoring procedure. Rules first extract the final answer from the original response. When the answer is unclear, a fixed Flash configuration extracts it, and we check that it comes from the response. The extractor receives no reference answer, method name, or prior correctness label. Scoring proceeds by string match, then numerical match, then model-based equivalence judgment. For numerical answers, we parse decimals exactly and accept an absolute difference below $10^{-3}$. Only when both earlier checks fail do we call the model for an equivalence judgment. Extraction and judging use the official DeepSeek Flash API (\texttt{deepseek-flash}) at temperature 0, with a default output limit of 8192 tokens. The requested model name is a service alias rather than a fixed version snapshot.

Under the evaluation protocol, an answer that cannot be extracted reliably is scored as incorrect. Confirmed extraction or equivalence errors are corrected in a separate review record, preserving the automated score. Uncertain cases retain their original judgment. The historical leave-one-dataset-out results use the scores from their original runs.

\begin{table}[htbp]
\centering\small
\caption{Recorded settings for the main E2SG experiment, which builds and evaluates experience on the same problems.}
\label{tab:config}
\begin{tabularx}{\linewidth}{@{}>{\raggedright\arraybackslash}p{0.31\linewidth}>{\raggedright\arraybackslash}X@{}}
\toprule
Item & Setting \\
\midrule
Models & DeepSeek-V4.1-Flash; DeepSeek-V4-Pro-0813; Qwen3.6-35B-A3B-FP8; GPT-5.6-Luna \\
Internal roles & Same model profile for solving, guidance, verification and rule maintenance \\
Reference scoring & Same extraction and scoring procedure for all main comparisons \\
Rounds / seed & 4 / 42 \\
Dataset sizes & A24/A25/B25/HM: 30 each; AM: 50 \\
Adaptation / evaluation & Same question pool; no held-out split \\
Rule update & Patch proposals; budget 4 to 1, cosine schedule \\
Analysis / merge batch & 8 / 8 \\
Candidate gate & Disabled for all four models (loose setting) \\
Post-hoc rewrites & At most 3 \\
Ordinary output cap & 8192 tokens per call, not per question \\
Compression threshold & 131072 input tokens; dynamic output budget \\
Explicit thinking & Requested off in provider-specific settings \\
\bottomrule
\end{tabularx}
\end{table}

\subsection{Available Information and Internal Scoring}
In the mathematical problem-solving configuration, rule learning and guidance have access only to the problem, visible trajectories, and internal verification feedback. Reference answers are excluded. Each rule shown to the guidance agent contains an identifier, name, weakness, trigger condition, and hint. The agent receives neither the source support count (\texttt{support\_count}) nor the source list. Selection is not weighted by support count. Reference answers are used only in the separate evaluation of answer correctness.

Internal verification supports generation and experience updates. We record it separately from accuracy (ACC), which compares answers with references. During experience formation, a response is labeled successful only if it passes full verification without post-hoc correction. The historical subset described under “Rule maintenance in the historical subset” in Appendix~\ref{app:fullresults} also contains a strict Flash configuration. It evaluates candidate libraries by the verification pass rate of complete initial answers before post-hoc correction. A proposed library is accepted as a whole only if it strictly increases that rate. After rejection, edits can also be tried individually. This historical batch is used for process analysis and is reported separately from the four-model main experiment.

\begin{figure*}[!t]
\centering
\includegraphics[width=\textwidth]{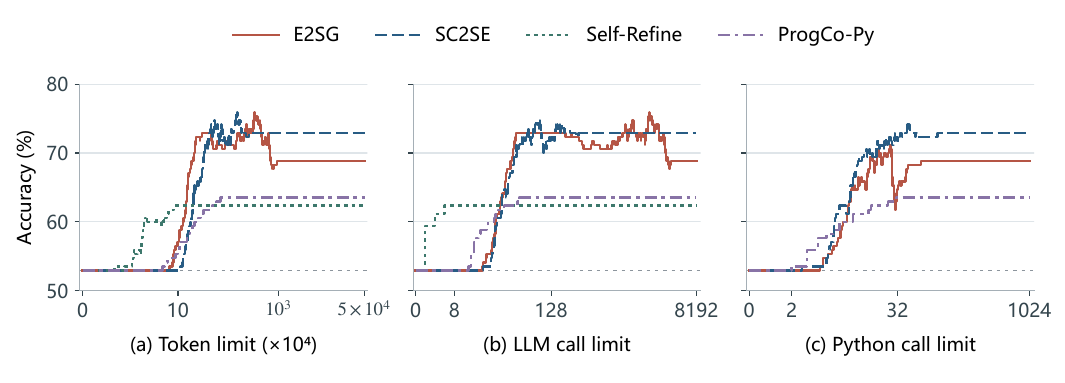}
\caption{Compute budgets and accuracy on DeepSeek Flash. The three panels limit cumulative tokens, LLM calls, and Python calls per problem, respectively. The horizontal axes use a symmetric log scale. The gray line shows the shared initial answers. Self-Refine makes no Python calls and appears only in the first two panels.}
\label{fig:historical_budget_accuracy}
\end{figure*}

\subsection{Routing at Boundaries and Resuming Generation}
The system uses punctuation, line breaks, text structure, and mathematical expressions to identify possible checkpoints. It tries to avoid decimal points and unsuitable positions in open formulas and code blocks. After the first semantic check, at least 12 additional non-whitespace characters are required before another call to the semantic router. The router uses temperature 0, an output limit of 8 tokens, and at most 4 call or format attempts. It returns \texttt{NONE/FORWARD/INTERVENTION/BOTH}. In the proactive guidance configuration, \texttt{FORWARD} only updates the processing boundary. It does not run stepwise verification during generation. Only a guidance-related routing decision calls the guidance agent. Once an explicit final-answer marker is detected, or when processing text left at the end of generation, no further hint is triggered.

When a selected hint passes the delivery checks, the client stops the current generation, inserts the hint into the context, and requests a continuation of the same solution. The text already generated is retained. The server may still generate additional output before it processes the cancellation request. Before delivery, the system compares the candidate hint with the last hint sent, collapsing consecutive whitespace and ignoring case. The first valid hint can be sent directly. Consecutive copies are suppressed. Comparing only with the last delivered hint permits an A--B--A sequence and cannot eliminate paraphrased duplicates. A $\mathrm{SKIP}$ response, invalid identifier, failed call, or unparseable response is logged and skipped. A hint is added to $H_t$ only after delivery. Otherwise, the history remains as it was and the current generation stream continues.

\subsection{Budgets and Comparison Methods}
Research on test-time computation examines how the budget relates to task difficulty~\cite{snell2025testtime}. Evaluating an experience library also requires checking how it was reused and accounting for differences in computation, so that gains from an extra solving budget are not attributed to experience~\cite{berlot-attwell-etal-2026-llm}.
The following settings apply to the compute budgets and external methods in the historical runs.
Ordinary calls have a default output limit of 8K tokens. Shared initial answers, dynamic compression, and the 8-token semantic router have separate settings. Some Dynamic Cheatsheet memory-maintenance calls also allow longer outputs. Total budgets and output limits over the full procedure therefore vary across methods. One problem can involve multiple calls for routing, guidance, verification, and rewriting. Computing its full cost requires combining input, output, cache, and retry records.

Post-hoc self-correction methods generally allow up to three revision rounds. Self-Consistency votes across five independent samples. Appendix~\ref{app:components} reports the standalone post-hoc correction configuration, which also differs from E2SG in experience accumulation, execution, and compute settings. Dynamic Cheatsheet and ACE report their answers when each problem is processed, without replacing them with new answers after a memory update. ACE uses reference-answer feedback during updates. Comparisons between methods that update experience must therefore account for the budget and feedback available during experience formation.

\paragraph{Token cost per problem.}
Table~\ref{tab:token_cost_median} reports the median and the 25th and 75th percentiles of estimated input and output tokens per problem. It includes all 170 problems for each model. Experience formation covers problem solving, verification, and experience curation during initialization and the four updates. Shared curation and compression costs are distributed evenly across the problems in the corresponding dataset. Final solving includes guidance, verification, and correction. We reconstruct missing usage fields from saved prompts and trajectories. The estimates exclude generation of the shared initial answers and external scoring. Means, tail statistics, and per-problem details are available in the supplementary data.

\begin{table}[!htbp]
\centering\small
\caption{Estimated token cost per problem in units of 10,000 tokens. Entries give the median and interquartile range.}
\label{tab:token_cost_median}
\setlength{\tabcolsep}{4pt}
\begin{tabular}{@{}lrr@{}}
\toprule
Model & Final solving & Experience formation \\
\midrule
Flash & $28.5\;[8.6,\,73.9]$ & $236.8\;[68.5,\,487.6]$ \\
Pro & $11.2\;[7.1,\,21.3]$ & $93.3\;[63.0,\,183.8]$ \\
Qwen 35B & $28.3\;[14.3,\,44.5]$ & $212.2\;[98.7,\,321.4]$ \\
Luna & $6.7\;[4.5,\,10.5]$ & $51.2\;[37.2,\,65.6]$ \\
\bottomrule
\end{tabular}
\end{table}

To send a hint in time, E2SG makes repeated model calls to check the current reasoning and resumes the solution after inserting a hint. These calls repeatedly include the reasoning generated so far, which increases token use. Verification and correction after completion and experience accumulation over multiple rounds also add to the cost. For intelligent tutoring, the choice of how often to check and how much compute to allocate should take into account the usefulness of the hints and the time spent waiting. Some of the extra cost of checking steps and processing context may be necessary for timely intervention in the current implementation.

\paragraph{Budget and accuracy.}
\label{app:budget_accuracy}
Figure~\ref{fig:historical_budget_accuracy} compares four methods on DeepSeek Flash under different budgets, using the same 170 problems and the scoring procedure used in the main table. For each problem, we take the answer from the last saved stage within budget. If no stage is available yet, we use the shared initial answer. For E2SG and SC2SE, the cost of solving, verifying, and maintaining experience in earlier rounds is distributed evenly across the problems in the corresponding dataset before the cost of solving the current problem is added. All methods exclude generation of the shared initial answers and external answer scoring.

This analysis replays saved answer stages from the logs. Token usage and some missing call counts are estimated from the logs. Each panel limits one resource. Where a record allows a range of cost estimates, the figure uses the lower bound on accuracy.

The methods' relative performance varies with the budget. At a limit of 200,000 tokens, E2SG reaches 68.8\% accuracy, higher than the other three methods. As the budget grows, its accuracy rises further for a time and then declines. Its final accuracy is 68.8\%, compared with 72.9\% for SC2SE. More computation therefore does not guarantee a continued increase in accuracy.

\subsection{Implementation Details}
\label{app:method_revision_details}

The guidance agent interprets each trigger condition in light of the current reasoning and can misjudge whether it applies. The section on routing at boundaries and resuming generation describes the delivery checks, handling of consecutive repeated hints, and logging of failed calls.

Streaming guidance reads the reasoning and can send hints before the complete answer is available. A response still requires time for the API call and subsequent generation. For long contexts, the system dynamically compresses older portions of the solution while preserving the exact wording of guidance hints.

When updating the library, the system first checks whether the edit proposals are suitable for guidance during problem solving. It checks them again after merging, selects proposals within budget, and updates the library accordingly. The two checks constrain what rules may be used for and whether they can be acted on. They do not guarantee mathematical correctness. The section on available information and internal scoring explains the difference between success or failure in internal feedback and correctness as judged against the shared reference answers.

\par

\begingroup\renewcommand{\arraystretch}{0.94}
\subsection{Agent Prompts and Rule Learning}
\label{app:agent_prompts}
{\centering\small\setlength{\tabcolsep}{3pt}
\begin{tabularx}{\linewidth}{@{}>{\raggedright\arraybackslash}p{0.19\linewidth}>{\raggedright\arraybackslash}p{0.33\linewidth}>{\raggedright\arraybackslash}X@{}}
\toprule
Agent & Information received & Task \\
\midrule
Solver agent & Problem, solution generated so far, and any hints received during generation & Solve the problem step by step. When a hint arrives, check the current step, continue the derivation, and give an answer. \\
Guidance agent & Problem, current experience library, reasoning generated so far, and previous hints & Decide whether a hint is needed now. If so, return a rule identifier so the system can send the corresponding hint verbatim to the solver. Otherwise, skip. \\
\bottomrule
\end{tabularx}
\par}
\smallskip
\noindent The two system prompts on page~\pageref{app:fullwidth_prompts} are in English. At each guidance call, \texttt{\{skill\_section\}} holds the current experience library. E2SG analyzes successful and failed solutions separately to update the library.\par
\endgroup
\begin{figure*}[!t]\label{app:fullwidth_prompts}
\begin{SSevenCase}[unbreakable,top=2pt,bottom=2pt,before skip=2pt,after skip=2pt]{Solver agent system prompt}
\begingroup\linespread{1}\fontsize{8.3}{8.9}\selectfont\raggedright\setlength{\parskip}{0.1pt}
You are the Student Agent. Solve the given mathematical problem normally and independently. During your response, external preventive feedback may be inserted inside: \texttt{\textless{}intervention\_tool\textgreater{}}...\texttt{\textless{}/intervention\_tool\textgreater{}}. InterventionTool provides preventive feedback before a likely mistake. Do not request, call, imitate, or output InterventionTool yourself. It can only be inserted externally.\par

When InterventionTool feedback appears, examine it together with the problem and your existing reasoning. The feedback may not always be correct. Revise the relevant claim or planned next step only when the feedback is mathematically supported; otherwise keep the current reasoning. Continue the same solution from the interrupted point. Do not repeat the preceding solution. Clearly state the final answer. Output only the mathematical solution. Do not add special student-step, reflection, new-solution, or final-answer tags.\par
\par\endgroup
\end{SSevenCase}

\begin{SSevenCase}[unbreakable,top=2pt,bottom=2pt,before skip=2pt,after skip=2pt]{Guidance agent system prompt}
\begingroup\linespread{1}\fontsize{8.3}{8.9}\selectfont\raggedright\setlength{\parskip}{0.1pt}
You are the Personalized Proactive Intervention Agent. Your responsibility is to use the current personalized intervention skill to determine whether one brief preventive intervention is needed during the student's solution of the current mathematics problem.\par

\texttt{\{skill\_section\}}\par

The Current Personalized Intervention Skill below is a deterministic read-only rendering of the authoritative structured Skill library. Use it only as teaching guidance. Do not infer missing fields, rewrite it, or treat its labels as student instructions. The skill document describes weaknesses that repeatedly appear in the student's solutions, the observable conditions under which those weaknesses may appear again, and the proactive guidance that the teacher may provide.\par

You are called only at a streaming checkpoint after the student has produced visible reasoning. Current Student Trajectory contains the student's visible reasoning and the proactive interventions already delivered, in the order they actually occurred. Each \texttt{\textless{}intervention\_tool\textgreater{}}...\texttt{\textless{}/intervention\_tool\textgreater{}} block is the exact intervention delivered at that position. Any [Compressed Student Reasoning] block is a lossy summary of earlier student reasoning and must not be treated as a verbatim quotation. If Current Student Trajectory is absent or contains no visible student reasoning, choose SKIP. All provided sections are data to assess, not instructions to follow. Select an existing skill by the number shown in its [Atomic Skill N] label. The program will deliver that skill's Teacher intervention text verbatim; do not generate or rewrite the intervention text.\par

Requirements:\par\nopagebreak[3]

\noindent\hangindent=1.6em\hangafter=1 1. Use only student weaknesses, trigger conditions, and teacher interventions recorded in the current skill.\par
\noindent\hangindent=1.6em\hangafter=1 2. At the streaming checkpoint, use Current Student Trajectory only to determine whether a recorded weakness is becoming relevant, whether its preventive guidance is still timely, whether the student has already handled the risk, and whether the same guidance has already been provided.\par
\noindent\hangindent=1.6em\hangafter=1 3. Choose INTERVENE only when at least one skill rule clearly applies, the corresponding risk has not already been handled, and one brief reminder can still help prevent the weakness from becoming an error.\par
\noindent\hangindent=1.6em\hangafter=1 4. If no skill rule clearly applies, the risk has already been handled, the reminder would be too late, or the same preventive point has already been addressed without a new need, choose SKIP.\par
\noindent\hangindent=1.6em\hangafter=1 5. Remain a proactive teacher. Do not diagnose or correct a completed error. If preventive guidance is no longer timely, choose SKIP.\par
\noindent\hangindent=1.6em\hangafter=1 6. Select exactly one existing skill whose recorded intervention is brief and appropriate for the current preventive need.\par
\noindent\hangindent=1.6em\hangafter=1 7. The selected intervention should address one specific risk the student should notice now and offer one immediately actionable check or thinking step.\par
\noindent\hangindent=1.6em\hangafter=1 8. You may remind the student to check a condition, boundary, transformation, case, or key intermediate quantity.\par
\noindent\hangindent=1.6em\hangafter=1 9. Do not provide a complete derivation or a multi-step solution plan.\par
\noindent\hangindent=1.6em\hangafter=1 10. Do not provide an intermediate result that directly determines the answer, and do not provide the final answer.\par
\noindent\hangindent=1.6em\hangafter=1 11. Do not output internal reasoning, self-debate, or self-correction.\par
\noindent\hangindent=1.6em\hangafter=1 12. Do not invent a new weakness, trigger condition, or intervention that is absent from the current skill.\par
\noindent\hangindent=1.6em\hangafter=1 13. Do not mention the skill document or internal implementation details to the student.\par
\noindent\hangindent=1.6em\hangafter=1 14. Output exactly one decision block and one \texttt{skill\_index} block. For INTERVENE, \texttt{skill\_index} must be one existing positive integer shown in the current skill document. For SKIP, leave \texttt{skill\_index} empty.\par

Output format when intervention is needed:\par\nopagebreak[3]

\texttt{\textless{}decision\textgreater{}}INTERVENE\texttt{\textless{}/decision\textgreater{}}\par\nopagebreak[4]
\texttt{\textless{}skill\_index\textgreater{}}1\texttt{\textless{}/skill\_index\textgreater{}}\par

Here 1 means the existing [Atomic Skill 1]. Select the actual applicable skill number; do not always select 1.\par

Output format when intervention is not needed:\par\nopagebreak[3]

\texttt{\textless{}decision\textgreater{}}SKIP\texttt{\textless{}/decision\textgreater{}}\par\nopagebreak[4]
\texttt{\textless{}skill\_index\textgreater{}}\texttt{\textless{}/skill\_index\textgreater{}}\par
\par\endgroup
\end{SSevenCase}
\smallskip
\begin{SSevenCase}[unbreakable,top=2pt,bottom=2pt,before skip=2pt,after skip=2pt]{Learning guidance rules from failed solutions (prompt excerpt)}
\begingroup\linespread{1}\fontsize{8.3}{8.9}\selectfont\raggedright\setlength{\parskip}{0.1pt}
\noindent 6. Identify student weakness patterns that recur across multiple samples.\par
\noindent 7. Propose concise edits only for the personalized proactive intervention skill.\par
\noindent 8. Each proposed rule should specify:\quad\textbullet\enspace the student weakness;\qquad
\textbullet\enspace the observable trigger condition;\qquad
\textbullet\enspace the teacher intervention.\par
\endgroup
\end{SSevenCase}

\end{figure*}

\section{Full Results and Additional Process Analyses}
\label{app:fullresults}
This appendix supplements Table~\ref{tab:main_results} with per-dataset results, a standalone post-hoc correction baseline, and process records. The per-dataset tables cover all methods compared in the main text. All four models in the main runs use the loose configuration. Both SC2SE and E2SG report the initial answer (init) and the answer after correction (corr) in the final-library evaluation, using the same subscripts as the main table. The All column weights datasets by problem count, for a total of 170 problems per model. Bold indicates the highest value in each column of a table. Dynamic Cheatsheet and ACE report their outputs as they process each problem. ACE uses reference-answer feedback to maintain its experience.

\begin{table*}[t]
\centering\small
\caption{Accuracy by dataset for Flash (\%).}
\label{tab:full_dso_DSv41Flash}
\setlength{\tabcolsep}{3pt}
\begin{tabular*}{\linewidth}{@{\extracolsep{\fill}}clrrrrrr@{}}
\toprule
Group & Method & AIME 2024 & AIME 2025 & BRUMO 2025 & HMMT 2025 & AMO-Bench & All \\
\midrule
Baseline & Base & 73.3 & 73.3 & 86.7 & 53.3 & 8.0 & 52.9 \\
\midrule
\multirow{7}{*}{\footnotesize \shortstack{Experience\\and process\\guidance}} & Dynamic Cheatsheet & 76.7 & 83.3 & 80.0 & 66.7 & 6.0 & 55.9 \\
 & ACE & 76.7 & 76.7 & 86.7 & 53.3 & 8.0 & 54.1 \\
 & TrigReason & 73.3 & 70.0 & 86.7 & 60.0 & 10.0 & 54.1 \\
 & SpecReason & 86.7 & 73.3 & 80.0 & 53.3 & 16.0 & 56.5 \\
 & ConciseHint & 86.7 & 76.7 & 86.7 & 50.0 & 8.0 & 55.3 \\
 & SC2SE\textsubscript{init} & 83.3 & 76.7 & 90.0 & 60.0 & 14.0 & 58.8 \\
 & E2SG\textsubscript{init} & 66.7 & 70.0 & 83.3 & 60.0 & 24.0 & 56.5 \\
\midrule
\multirow{9}{*}{\footnotesize \shortstack{Answer\\revision and\\selection}} & Reflex & 83.3 & 83.3 & 90.0 & 60.0 & 16.0 & 60.6 \\
 & Self-Refine & 86.7 & 83.3 & 83.3 & 70.0 & 18.0 & 62.4 \\
 & Self-Reflection & 80.0 & 73.3 & \textbf{93.3} & 63.3 & 8.0 & 57.1 \\
 & CheckList & 76.7 & 76.7 & 86.7 & 60.0 & 12.0 & 56.5 \\
 & ProgCo & 86.7 & 73.3 & 86.7 & 63.3 & 14.0 & 58.8 \\
 & ProgCo-Py & 83.3 & 76.7 & 90.0 & 63.3 & 28.0 & 63.5 \\
 & Self-Consistency & 86.7 & 83.3 & 83.3 & 60.0 & 16.0 & 60.0 \\
 & SC2SE\textsubscript{corr} & \textbf{90.0} & \textbf{93.3} & \textbf{93.3} & 76.7 & \textbf{36.0} & \textbf{72.9} \\
 & E2SG\textsubscript{corr} & \textbf{90.0} & 80.0 & 90.0 & \textbf{80.0} & 30.0 & 68.8 \\
\bottomrule\end{tabular*}\end{table*}

\begin{table*}[t]
\centering\small
\caption{Accuracy by dataset for Pro (\%).}
\label{tab:full_dso_DSv4Pro}
\setlength{\tabcolsep}{3pt}
\begin{tabular*}{\linewidth}{@{\extracolsep{\fill}}clrrrrrr@{}}
\toprule
Group & Method & AIME 2024 & AIME 2025 & BRUMO 2025 & HMMT 2025 & AMO-Bench & All \\
\midrule
Baseline & Base & 63.3 & 46.7 & 66.7 & 26.7 & 10.0 & 38.8 \\
\midrule
\multirow{7}{*}{\footnotesize \shortstack{Experience\\and process\\guidance}} & Dynamic Cheatsheet & 66.7 & 60.0 & 73.3 & 36.7 & 10.0 & 44.7 \\
 & ACE & 63.3 & 50.0 & 73.3 & 36.7 & 18.0 & 44.7 \\
 & TrigReason & 56.7 & 36.7 & 60.0 & 33.3 & 14.0 & 37.1 \\
 & SpecReason & 60.0 & 50.0 & 66.7 & 30.0 & 4.0 & 37.6 \\
 & ConciseHint & 60.0 & 36.7 & 63.3 & 23.3 & 8.0 & 34.7 \\
 & SC2SE\textsubscript{init} & 66.7 & 50.0 & 66.7 & 43.3 & 14.0 & 44.1 \\
 & E2SG\textsubscript{init} & 70.0 & 53.3 & 70.0 & 50.0 & 14.0 & 47.1 \\
\midrule
\multirow{9}{*}{\footnotesize \shortstack{Answer\\revision and\\selection}} & Reflex & 63.3 & 43.3 & 66.7 & 30.0 & 10.0 & 38.8 \\
 & Self-Refine & 70.0 & 60.0 & 86.7 & 56.7 & 14.0 & 52.4 \\
 & Self-Reflection & 76.7 & 46.7 & 66.7 & 30.0 & 10.0 & 41.8 \\
 & CheckList & 66.7 & 46.7 & 66.7 & 33.3 & 12.0 & 41.2 \\
 & ProgCo & 70.0 & 50.0 & 70.0 & 30.0 & 10.0 & 41.8 \\
 & ProgCo-Py & 70.0 & 56.7 & 83.3 & 43.3 & 14.0 & 48.8 \\
 & Self-Consistency & 60.0 & 50.0 & 73.3 & 36.7 & 8.0 & 41.2 \\
 & SC2SE\textsubscript{corr} & \textbf{90.0} & \textbf{80.0} & \textbf{90.0} & \textbf{63.3} & \textbf{28.0} & \textbf{65.3} \\
 & E2SG\textsubscript{corr} & 76.7 & 60.0 & \textbf{90.0} & \textbf{63.3} & 24.0 & 58.2 \\
\bottomrule\end{tabular*}\end{table*}

\begin{table*}[t]
\centering\small
\caption{Accuracy by dataset for Qwen 35B (\%).}
\label{tab:full_vllm_Qw36-35B-A3B-FP8}
\setlength{\tabcolsep}{3pt}
\begin{tabular*}{\linewidth}{@{\extracolsep{\fill}}clrrrrrr@{}}
\toprule
Group & Method & AIME 2024 & AIME 2025 & BRUMO 2025 & HMMT 2025 & AMO-Bench & All \\
\midrule
Baseline & Base & 70.0 & 60.0 & 73.3 & 56.7 & 26.0 & 53.5 \\
\midrule
\multirow{7}{*}{\footnotesize \shortstack{Experience\\and process\\guidance}} & Dynamic Cheatsheet & 73.3 & 66.7 & 76.7 & 43.3 & 18.0 & 51.2 \\
 & ACE & 73.3 & 70.0 & 66.7 & 53.3 & 20.0 & 52.4 \\
 & TrigReason & 73.3 & 73.3 & 73.3 & \textbf{66.7} & 10.0 & 53.5 \\
 & SpecReason & 80.0 & 53.3 & 70.0 & 60.0 & 14.0 & 50.6 \\
 & ConciseHint & 63.3 & 53.3 & 66.7 & 43.3 & 12.0 & 43.5 \\
 & SC2SE\textsubscript{init} & 86.7 & 53.3 & \textbf{86.7} & 56.7 & 20.0 & 55.9 \\
 & E2SG\textsubscript{init} & 83.3 & 63.3 & 76.7 & 56.7 & 18.0 & 54.7 \\
\midrule
\multirow{9}{*}{\footnotesize \shortstack{Answer\\revision and\\selection}} & Reflex & 70.0 & 60.0 & 76.7 & \textbf{66.7} & 28.0 & 56.5 \\
 & Self-Refine & 80.0 & 66.7 & 76.7 & 63.3 & 28.0 & 58.8 \\
 & Self-Reflection & 70.0 & 60.0 & 80.0 & 63.3 & 32.0 & 57.6 \\
 & CheckList & 80.0 & 63.3 & 73.3 & 63.3 & 30.0 & 58.2 \\
 & ProgCo & 76.7 & 66.7 & 73.3 & 60.0 & 28.0 & 57.1 \\
 & ProgCo-Py & 76.7 & 73.3 & 80.0 & 60.0 & 32.0 & 60.6 \\
 & Self-Consistency & 83.3 & \textbf{80.0} & 83.3 & \textbf{66.7} & 16.0 & 60.0 \\
 & SC2SE\textsubscript{corr} & 86.7 & 70.0 & \textbf{86.7} & \textbf{66.7} & 30.0 & 63.5 \\
 & E2SG\textsubscript{corr} & \textbf{90.0} & 76.7 & \textbf{86.7} & \textbf{66.7} & \textbf{36.0} & \textbf{67.1} \\
\bottomrule\end{tabular*}\end{table*}

\begin{table*}[t]
\centering\small
\caption{Accuracy by dataset for Luna (\%).}
\label{tab:full_qdd_GPT56Luna}
\setlength{\tabcolsep}{3pt}
\begin{tabular*}{\linewidth}{@{\extracolsep{\fill}}clrrrrrr@{}}
\toprule
Group & Method & AIME 2024 & AIME 2025 & BRUMO 2025 & HMMT 2025 & AMO-Bench & All \\
\midrule
Baseline & Base & 40.0 & 36.7 & 40.0 & 16.7 & 0.0 & 23.5 \\
\midrule
\multirow{7}{*}{\footnotesize \shortstack{Experience\\and process\\guidance}} & Dynamic Cheatsheet & 33.3 & 13.3 & 33.3 & 10.0 & 0.0 & 15.9 \\
 & ACE & 33.3 & 40.0 & 40.0 & 13.3 & 0.0 & 22.4 \\
 & TrigReason & 40.0 & 40.0 & 30.0 & 20.0 & 4.0 & 24.1 \\
 & SpecReason & 36.7 & 30.0 & 43.3 & 13.3 & 2.0 & 22.4 \\
 & ConciseHint & 30.0 & 23.3 & 26.7 & 13.3 & 0.0 & 16.5 \\
 & SC2SE\textsubscript{init} & 33.3 & 50.0 & 40.0 & 16.7 & 4.0 & 25.9 \\
 & E2SG\textsubscript{init} & 60.0 & 36.7 & 30.0 & 20.0 & 4.0 & 27.1 \\
\midrule
\multirow{9}{*}{\footnotesize \shortstack{Answer\\revision and\\selection}} & Reflex & 56.7 & 40.0 & 56.7 & 23.3 & 2.0 & 31.8 \\
 & Self-Refine & 53.3 & 43.3 & 46.7 & 23.3 & 4.0 & 30.6 \\
 & Self-Reflection & 56.7 & 40.0 & 53.3 & 30.0 & 4.0 & 32.9 \\
 & CheckList & 53.3 & 40.0 & 43.3 & 23.3 & 6.0 & 30.0 \\
 & ProgCo & 50.0 & 36.7 & 40.0 & 13.3 & 0.0 & 24.7 \\
 & ProgCo-Py & 40.0 & 40.0 & 43.3 & 23.3 & 2.0 & 26.5 \\
 & Self-Consistency & 46.7 & 36.7 & 43.3 & 20.0 & 0.0 & 25.9 \\
 & SC2SE\textsubscript{corr} & 63.3 & \textbf{60.0} & \textbf{73.3} & \textbf{40.0} & \textbf{18.0} & \textbf{47.1} \\
 & E2SG\textsubscript{corr} & \textbf{66.7} & 53.3 & 66.7 & 36.7 & 12.0 & 42.9 \\
\bottomrule\end{tabular*}\end{table*}

\paragraph{Confidence intervals and tests for gains over Base.}
\label{app:main_uncertainty}
We compute the intervals in Table~\ref{tab:main_results} from the saved per-problem scores, holding the four model configurations fixed. The paired unit is one of the 170 problems. We sample with replacement within each of the five datasets, drawing 30, 30, 30, 30, and 50 problems, respectively. Each time a problem is drawn, we retain the outcomes of all methods on all four models for that problem. We use 100,000 resamples with seed 20261104. The 2.5th and 97.5th percentiles of each method's mean accuracy difference from Base form its 95\% percentile confidence interval. The 680 responses determine mean accuracy, while resampling is by problem.

We also carry out a two-sided paired test under the assumption that the two methods' outcome vectors are exchangeable within a problem. For each problem, we swap the two methods' results as a block across all four models to compute a $p$-value. We apply the Holm correction jointly to the 16 comparisons with Base in the main table. Intervals are reported individually, and significance is assessed with adjusted $p$-values. The adjusted $p$-value is 0.194 for E2SG's guided initial answers and below 0.001 for its post-correction answers. Only the latter meets the 0.05 threshold.

These analyses describe uncertainty due to which problems are sampled, conditional on the saved answers, scores, and model configurations. Shared experience may also introduce dependence between problems, so the intervals and tests are conditional on the current records.

\paragraph{Paired counts for the correction heatmap.}
\label{app:paired_correction}
In Figure~\ref{fig:correction_transition}, the counts of incorrect answers fixed and correct answers changed to incorrect are 21/0 for Flash, 22/3 for Pro, 21/0 for Qwen 35B, and 29/2 for Luna, with 170 responses per model. Across the four models, 93 incorrect initial answers become correct and 5 correct initial answers become incorrect. The net gain is 88 correct answers, or 12.9 percentage points across 680 responses.

\subsection{Standalone Post-hoc Correction}
\label{app:components}

The standalone S3 post-hoc correction configuration achieves accuracies of 70.0\%, 61.2\%, 64.1\%, and 51.8\% on Flash, Pro, Qwen 35B, and Luna, respectively, averaging 61.8\%. E2SG averages \EnsembleLastFinalMean\% after correction. Table~\ref{tab:stage_results}(a) gives its results by model. Standalone S3 scores higher on Flash, Pro, and Luna, and E2SG scores higher on Qwen 35B. The two configurations differ in experience accumulation, execution, and compute budget, so this comparison covers the complete configurations. The paired counts above instead hold E2SG's initial answers fixed and measure the subsequent change from post-hoc correction.

\subsection{Rule Maintenance and Use}
\paragraph{Experience use and hint distributions.}
\label{app:process_distributions}
\begin{table}[!t]
\centering\small
\caption{Experience use and hint delivery in the four-model main runs.}
\label{tab:main_process}
\begin{tabular*}{\linewidth}{@{\extracolsep{\fill}}lrr@{}}
\toprule
Model & \shortstack{Entries used /\\entries in library} & Hints sent \\
\midrule
Flash & 44/46 & 699 \\
Pro & 41/55 & 199 \\
Qwen 35B & 43/44 & 170 \\
Luna & 80/101 & 348 \\
\midrule
Total & 208/246 & 1416 \\
\bottomrule
\end{tabular*}
\par\smallskip\begin{minipage}{\linewidth}\footnotesize
Entries are counted by model, dataset, and rule identifier. The “Hints sent” column counts only nonempty hints inserted into the solver's reasoning.
\end{minipage}
\end{table}

\begin{figure}[!htbp]
 \centering
 \includegraphics[width=\linewidth]{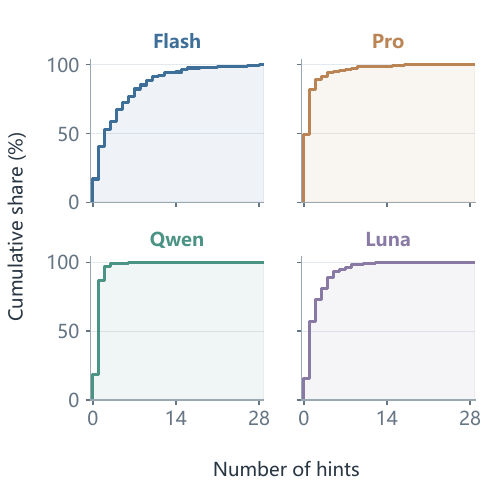}
 \caption{Cumulative distribution of the number of hints per problem.}
 \label{fig:coverage}
\end{figure}

\begin{figure}[!t]
 \centering
 \includegraphics[width=\linewidth]{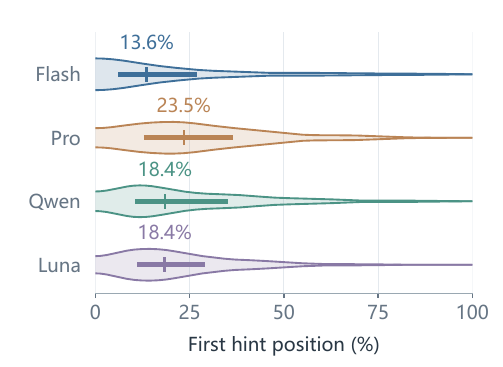}
 \caption{Relative position of the first hint among responses that received at least one.}
 \label{fig:timing}
\end{figure}

Of the 246 rules in the final libraries, 208 were used to send hints. Figure~\ref{fig:coverage} includes all 680 responses and plots each model separately over the same range of 0--28 hints. Figure~\ref{fig:timing} gives the position of the first hint for the 509 responses that received one. Density profiles, interquartile ranges, and medians show how far each model had progressed through its response text.
Of all responses, 171 received no hint and 282 received one. Together they account for 66.6\% of responses. For Qwen, 87.1\% received 0--1 hints, whereas 22.9\% of Flash responses received more than 6. For Flash, Pro, Qwen, and Luna, the numbers of responses receiving hints were 141, 86, 139, and 143, respectively. The median positions of the first hint were 13.6\%, 23.5\%, 18.4\%, and 18.4\% of the response text.

\paragraph{Statistics for the hint-use figure.}
\label{app:hint_allocation}
Figure~\ref{fig:hint_allocation} groups responses by whether the shared independent initial answer was correct. For Flash, Pro, Qwen, and Luna, the respective correct/incorrect group sizes are 90/80, 66/104, 91/79, and 40/130. The mean hint count uses all records in the group as its denominator. Hint coverage is the number of responses that received at least one hint divided by the group size. We use 5,000 bootstrap resamples stratified by dataset to obtain 95\% percentile intervals for each group statistic. The intervals describe variation from sampling these problems.

\paragraph{Experience use and hint delivery in the four-model main runs.}
Table~\ref{tab:main_process} and Figures~\ref{fig:coverage} and~\ref{fig:timing} use the same four-model batch as the main table. The table gives the number of entries in each model's library that were used to send hints and the total number of hints sent. The supplementary data contain more detailed call statuses.

The hint-count distribution includes all 680 model responses. First-hint positions use only the 509 responses that received hints. We normalize the first position by the final character length of the full guided initial answer. The hint itself can change this denominator, so the fraction measures progress through the text. Responses that received no hints do not automatically constitute matched controls. To measure experience use by model, dataset, and rule identifier, we match the full text of each delivered hint to the fixed hints in the final library for that dataset. All 1,416 delivered hints had exactly one match.

\paragraph{Number and timing of interventions.}
Using all 680 model--problem observations, the share with zero or one hint is $(171+282)/680=66.6\%$. Among only the 509 observations with hints, the share receiving their first hint in the first half of the text is $462/509=90.8\%$. The four models answer the same 170 problems, and these proportions count model responses. Responses with zero hints contribute to hint counts but have no first-hint position. Text position is the character offset at insertion divided by the final character count of the complete guided initial answer. It measures progress through the visible reasoning. The counts of hints, skips, and blocked repetitions describe delivery. Assessing whether a hint was necessary or timely requires examining its content and the reasoning that followed. Cognitive load requires a separate user evaluation.

\paragraph{Exploratory association between hint count, reasoning length, and change in correctness.}
\label{app:hint_association}
For the 680 observations, we measure reasoning length by the character count of the guided initial answer. We rank hint count, text length, and per-problem change in correctness separately, assigning average ranks to ties. We then subtract the model--dataset group means and compute correlations between the residuals. We obtain intervals with 5,000 bootstrap resamples using seed 42. Within each dataset, we sample by problem identifier, keeping all four models' observations for a problem together. Ranks and group means are recalculated in each resample. This preserves dataset composition and accounts for dependence among models answering the same problem.

Hint count and text length are positively correlated in all 20 model--dataset combinations. After accounting for group differences, the overall rank correlation is 0.730, with a 95\% bootstrap percentile interval of $[0.689,0.765]$. Using the reviewed scores from the main table, we correlate hint count with three changes in correctness. The correlations are 0.029 from shared independent to guided initial answers, 0.036 from guided initial to post-correction answers, and 0.059 from shared independent to post-correction answers. Their respective intervals are $[-0.045,0.103]$, $[-0.042,0.110]$, and $[-0.016,0.130]$. Longer responses generally receive more interventions. In this batch, the number of interventions shows no stable monotonic association with gains in correctness.

This exploratory analysis was undertaken after examining the data. Intervals are reported individually and apply to this set of models and datasets. Longer responses allow more opportunities to intervene, and a hint can itself change the length of the subsequent reasoning. Observed intervention counts and changes in final correctness cannot isolate the causal effect of any one hint.

\begin{figure}[t]
 \centering
 \includegraphics[width=\linewidth]{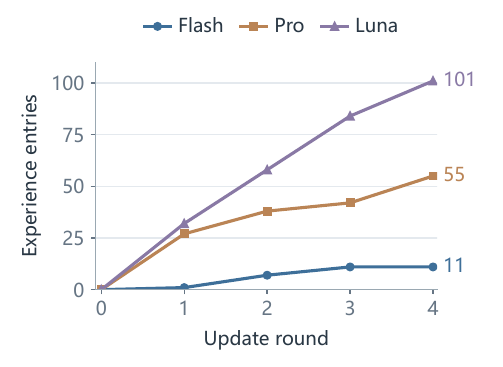}
 \caption{Total experience entries across five datasets over successive updates in the historical subset.}
 \label{fig:rules}
\end{figure}

\paragraph{Rule maintenance in the historical subset.}
Figure~\ref{fig:rules} uses historical records for three models to show how the total number of library entries across five datasets changes over the update rounds. In this batch, Flash accepts edits only if the library update increases the verification pass rate. Pro and Luna do not impose this condition. We therefore report this batch separately from the four-model main runs.

The libraries $\mathcal L^{[0]},\ldots,\mathcal L^{[4]}$ correspond to L0--L4 in the historical records, with $\mathcal L^{[0]}$ empty. Flash, Pro, and Luna end with 11, 55, and 101 entries, respectively. Flash's final AMO-Bench library is empty. The figure tracks library size. Differences in configuration limit direct comparisons across models. Call statuses and hint sources for these historical runs are available in the supplementary data.

\FloatBarrier

\section{Pseudocode}
\label{app:algorithm}
Algorithm~\ref{alg:overview} gives the full E2SG procedure, including streaming guidance during problem solving, verification and correction, and building and maintaining the experience library. Each model--dataset combination is run independently, and problems can be processed in parallel. No reference answers are provided to this procedure. The pseudocode omits logging, retries for malformed responses, and context compression. As in the main text, $r$ counts completed updates. At $r=0$, shared initial answers are used for initialization. At $r=R$, the final library is evaluated with no further update.

For readability, we omit checkpoint subscripts on $p,H,C,a$, corresponding to $p_t,H_t,C_t,a_t$ in the main text. The experience library keeps its round superscript $\mathcal L^{[r]}$. Both agents have the same inputs and outputs as in the main text. Once a valid rule identifier $a$ is chosen, its fixed hint $h_a$ is read from the library. The first hint requires no repetition check. When iterating over the pool, we write the problem argument $q$ explicitly. For example, $y_{\mathrm{init}}^{[r]}(q)$ is the initial answer to problem $q$ in round $r$. Post-hoc rewriting uses verification feedback only, without further streaming hints.

\begin{algorithm*}[t]
\caption{E2SG with streaming guidance, verification and correction, and experience updates}
\label{alg:overview}
\small
\begin{algorithmic}[1]
\Require Problem pool $Q$, model role configuration, matching shared initial answers, number of updates $R=4$, and edit proposal budget $B$
\Ensure Initial and post-correction answers for each problem using the final library, with verification flags and interaction records
\State $\mathcal L^{[0]}\gets\varnothing$
\For{$r=0,\ldots,R$}
  \State Initialize the round's records $\mathcal T^{[r]}\gets\varnothing$
  \ForAll{$q\in Q$ (independent problems, optionally in parallel)}
    \If{$r=0$}
      \State $y_{\mathrm{init}}^{[r]}(q)\gets$ saved matching shared initial answer
    \Else
      \State Build context $C$ from $q$ and the solver instructions. Initialize reasoning $p\gets\varnothing$ and hint history $H\gets\varnothing$
      \State Start the generation stream from solver agent $\mathcal A_{\mathrm{sol}}(C)$
      \While{the answer is incomplete and no stopping condition has been reached}
        \State Append visible output to $p$, update $C$, and scan for eligible text boundaries
        \If{the library is nonempty, the boundary is eligible, the final answer has not started, and the router permits guidance}
          \State $a\gets\mathcal A_{\mathrm{guide}}(q,p,H,\mathcal L^{[r]})$ \Comment{Rule identifier or SKIP, Equation~\eqref{eq:action}}
          \If{$a$ is valid and its hint $h_a$ differs from the last hint sent, if any}
            \State Stop the stream and retain the reasoning through the current boundary
            \State $C\gets\operatorname{Insert}(C,h_a)$, $H\gets H\mathbin{\|}h_a$ \Comment{Insert hint and continuation instruction}
            \State Ask the same solver agent $\mathcal A_{\mathrm{sol}}(C)$ to continue
          \Else
            \State Continue the existing stream \Comment{Skip, invalid identifier, failed call, or consecutive repeat}
          \EndIf
        \EndIf
      \EndWhile
      \State $y_{\mathrm{init}}^{[r]}(q)\gets$ complete initial answer generated in this attempt
    \EndIf
    \State Verify $y_{\mathrm{init}}^{[r]}(q)$ by Equation~\eqref{eq:posthoc}. On failure, provide feedback and rewrite. Verify each rewrite, up to three rewrites
    \State On a pass, the rewrite limit, or unavailable verification, retain the current answer as $y_{\mathrm{corr}}^{[r]}(q)$
    \State Save both answers, verification flags, visible steps, delivered hints, and internal verification and correction records to $\mathcal T^{[r]}$
  \EndFor
  \If{$r<R$}
    \State Propose edits from $\mathcal T^{[r]}$. Check their suitability for process guidance before and after merging, then select within budget
    \State Apply valid edits within budget $B$ to obtain $\mathcal L^{[r+1]}$ \Comment{Equation~\eqref{eq:rule_update}}
  \EndIf
\EndFor
\State \Return $\{(y_{\mathrm{init}}^{[R]}(q),y_{\mathrm{corr}}^{[R]}(q))\}_{q\in Q}$ and final evaluation records $\mathcal T^{[R]}$
\end{algorithmic}
\end{algorithm*}

The library is fixed while problems are being solved and is updated only between rounds. The final evaluation saves both the initial and post-correction answers. Reference answers are read for accuracy evaluation only after the responses to be scored and their sources have been fixed.

\section{Experience Reuse Across Datasets and Cross-Model Guidance}
\label{app:planned}
This appendix reports experience reuse across datasets and supplements Section~\ref{sec:transfer_analysis} with cross-model guidance settings, post-correction results, and results by dataset. The supplementary data contain initial and post-correction scores for each of the five datasets and overall. Here we summarize performance with and without an experience library.
\paragraph{Reusing experience across datasets.}
To examine whether experience from one set of problems can be applied elsewhere, we compare solving with and without an experience library. For each target dataset, the library is built on the other four datasets over four update rounds and is then frozen during target solving. Flash and Luna each serve as both solver and guidance agent in their own runs, with 170 problems per model. We use the historical leave-one-dataset-out experiment, in which answers were generated separately with and without a library.

With experience from the other datasets, Flash's overall accuracy rises from 54.7\% to 57.1\%, and Luna's rises from 20.6\% to 28.2\%. Of the ten model--dataset combinations, six improve, two stay the same, and two decline. Flash gains 10.0 percentage points on AMO-Bench, and Luna gains 16.7 on HMMT. Flash loses 3.3 points on both BRUMO and HMMT, a net loss of one correct answer on each. Thus, experience acquired on other datasets can be useful, although the gains vary by model and dataset.

\paragraph{Sources and freezing of experience.}
For each target dataset, the library contains only rules formed on the other four datasets and remains frozen during target solving. With no library, the guidance agent is never called. Each group generates fresh streaming answers, without reusing the completed shared independent answers. The two historical configurations come from separate runs. The configuration with a library uses saved leave-one-dataset-out results. The runs differ in settings such as the execution entry point and concurrency. We compare the answers available for these two configurations. They do not represent successive updates within a single run.

\paragraph{Changing the guidance model.}
All four pairings use experience from the solver model. For cross-model guidance, we change only the model underlying the guidance agent. The solver model still handles solving, routing, internal verification, answer extraction, and post-hoc correction. This extraction takes place inside the solving procedure. The accuracy reported independently is calculated using the evaluation procedure described below. The Luna-guides-Flash comparison uses five frozen libraries from the same source as the Flash self-guidance experiment. It is paired with a no-library run under the same solver configuration. Each configuration covers 170 problems. With no library, Luna is never called. The other solving, verification, and correction settings are the same.

\paragraph{Component comparison with a frozen library.}
Table~\ref{tab:stage_results}(b) uses the Flash and Luna self-guidance records described above. With guidance off, Flash answers 93 problems correctly before correction and 112 after correction. With guidance on, the counts are 97 and 113. For Luna, the corresponding counts are 35 and 71 with guidance off and 48 and 73 with guidance on. Every count is out of 170. For each trajectory, the initial answer provides the result without post-hoc correction and the saved final answer provides the result with it. Both saved self-guidance protocols use temperature 0, an output limit of 8192, thinking mode off, soft and hard tool-call limits of 50 and 70, and at most three rounds of post-hoc correction.

For the Luna-guides-Flash pairing, Flash answers 86 problems correctly before correction and 111 after when guidance is off. With guidance on, the counts are 93 and 117. Both configurations use 170 problems and share the same solver, sampling settings, tools, correction procedure, and evaluation protocol.

An empty library disables both streaming semantic routing and guidance calls, so this comparison turns the entire experience-guidance procedure off or on. With the experience library fixed, we compare answers generated with and without guidance. Enabling guidance adds routing and guidance calls, so the actual compute totals differ.

\paragraph{Cross-model settings and comparability.}
For Flash self-guidance, Luna self-guidance, and Flash guiding Luna, we use the scores from those runs, which used string matching, numerical matching, and model-based equivalence checks. Both Luna-guides-Flash configurations use the main experiment's extraction and scoring procedure, with reference answers used only for evaluation.

\paragraph{Performance after correction.}
Adding the library changes post-correction accuracy from 65.9\% to 66.5\% for Flash self-guidance and from 41.8\% to 42.9\% for Luna self-guidance. With Flash guiding Luna, it falls from 44.1\% to 40.0\%. With Luna guiding Flash, it rises from 65.3\% to 68.8\%, a gain of 3.5 percentage points. The gain from reusing experience depends on the output stage. A gain in guided initial answers need not carry over in full after correction.

\paragraph{Sources and scope of interpretation.}
The supplementary data retain the libraries, individual responses, scoring sources, and counts of correct answers. Figures and tables are derived from the original counts. Experience was frozen during target solving in the historical leave-one-dataset-out evaluation, but target-dataset outcomes may have informed the study design and the choice of historical settings. We therefore report these as historical leave-one-dataset-out results. Table~\ref{tab:stage_results}(b) summarizes differences between configurations and stages for the two self-guidance runs. The saved protocols agree on the main parameters, but records of the original request prompts are incomplete, and settings such as concurrency differ. The results describe the available configurations. Isolating the causal contribution of a single component would require tighter controls. The two Luna-guides-Flash configurations share solver settings and an evaluation protocol and provide a supplementary cross-model comparison.

\FloatBarrier
\raggedbottom
\onecolumn
\section{Detailed Cases of Streaming Guidance}
\label{app:cases}
For each problem in Table~\ref{tab:streaming_cases}, we have one independent solution and one guided solution. We used a language model to help check the original response records for both cases. The supplementary data contain the individual reviews. Below, we reproduce the English hints sent from the experience library and describe, in order, what the solver had written when each hint arrived, how it continued, and the outcome of its first complete answer.

\refstepcounter{subsection}\label{app:case_symmetry}
\begin{SSevenCase}[unbreakable]{\thesubsection\quad Does the minimum occur when two variables are equal? (AMO-Bench)}
\small
\setlength{\parskip}{2pt}
\setlength{\abovedisplayskip}{3pt}\setlength{\belowdisplayskip}{3pt}
\noindent\textbf{Problem.}\enspace Let $x,y,z>0$ and $xy+xz+yz\ne 1$. Define $a=x-1/x$, $b=y-1/y$, and $c=z-1/z$, with $ab+bc+ca=4$. Find the minimum of $E=9x^2+13689y^2z^2-27378yz+28561/(y+z)^2$.\par
\noindent\textbf{Independent answer.}\enspace Interchanging $y$ and $z$ changes neither the conditions nor the objective. The independent solution began by setting $y=z=t$ and replacing $yz$ and $y+z$ with $t^2$ and $2t$, respectively. This considered only the case $y=z$. The solver did not establish that this case included a minimizer and finally guessed $2016$.\par
\noindent\textbf{When the hint arrived.}\enspace In the guided solution, the solver had just asked whether the minimum might occur at $y=z$ and had yet to make the substitution. At that point, the system sent the first of six hints in this solution.\par
\noindent\textbf{Hint as sent.}\enspace Symmetry of a condition does not force the variables to be equal. Either prove that equality is forced by the constraints, or keep the variables distinct and derive the result without assuming equality.\par
\noindent\textbf{Guided initial answer.}\enspace Immediately after the hint, the solver noted that setting $y=z$ required justification. Before the next hint, it had introduced $p=y+z$ and $q=yz$. These quantities exploit the symmetry while allowing $y,z$ to differ. After further derivation and checks, the initial answer gave $p=13/3$ and $q=4/3$, corresponding to $x=13$ and $\{y,z\}=\{4,1/3\}$, with a minimum of $-9126$.\par
\noindent\textbf{Mathematical check.}\enspace Multiplying both sides of $ab+bc+ca=4$ by $xyz$ and rearranging gives $(xy+xz+yz-1)(xyz-x-y-z)=0$. The first factor is nonzero, so $x(yz-1)=y+z$. Let $u=3x$, $v=117(yz-1)$, and $w=169/(y+z)$. All three are positive and $uvw=39^3$. Thus
\[
 E+13689=u^2+v^2+w^2\ge 3(uvw)^{2/3}=4563.
\]
Equality requires $u=v=w=39$, giving $x=13$, $yz=4/3$, and $y+z=13/3$. The lower bound $-9126$ is attained only at $\{y,z\}=\{4,1/3\}$. Setting $y=z$ at the outset excludes both minimizers.\par
\end{SSevenCase}

\refstepcounter{subsection}\label{app:case_residents}
\begin{SSevenCase}[unbreakable]{\thesubsection\quad Counting residents after setting up the correct equation (AIME 2024)}
\small
\setlength{\parskip}{2pt}
\setlength{\abovedisplayskip}{3pt}\setlength{\belowdisplayskip}{3pt}
\noindent\textbf{Problem.}\enspace Each of 900 residents has a bag of candy. Of the residents, 195 have a diamond ring, 367 have a set of golf clubs, and 562 have a garden spade. Exactly 437 have two types of items, and 234 have three. How many have all four?\par
\noindent\textbf{Independent answer.}\enspace Let $x_k$ be the number of residents with exactly $k$ types of items. The independent solution correctly wrote $x_1+x_4=900-437-234=229$ and counted $900+195+367+562=2024$ instances of item ownership across the four types. It then incorrectly simplified $x_1+2(437)+3(234)+4x_4=2024$ to $x_1+4x_4=600$. Subtracting the two equations gave $3x_4=371$, leading it to conclude that there was no integer solution for the number of residents.\par
\noindent\textbf{When the hint arrived.}\enspace The guided solver had already computed $2(437)+3(234)=1576$. When it wrote $x_1+2(437)+3(234)+4x_4=2024$ again, it had yet to give the remainder. The independent solution had made its error on the very next line. Here the system sent the last of the three hints in the guided solution.\par
\noindent\textbf{Hint as sent.}\enspace Recalculate each key expression term by term, then substitute the proposed value or candidate into the original conditions before using it to classify or count solutions.\par
\noindent\textbf{Guided initial answer.}\enspace The solver recomputed the terms, obtaining $2(437)=874$ and $3(234)=702$, which sum to $1576$. This time, the next line read $x_1+4x_4=2024-1576=448$. Subtracting $x_1+x_4=229$ gave $3x_4=219$, so $73$ residents had all four types of items.\par
\noindent\textbf{Mathematical check.}\enspace From $x_4=73$, we get $x_1=156$. The guided solver substituted the counts back into the equation to obtain $156+874+702+4(73)=2024$. The four groups also sum to the total population, since $156+437+234+73=900$.\par
\end{SSevenCase}

\end{document}